\documentclass[11pt]{article}
\usepackage[margin=1in]{geometry}
\usepackage{amsmath,amssymb,amsthm,mathtools,bm}
\usepackage{booktabs,tabularx,array,longtable}
\usepackage{graphicx}
\usepackage{algorithm}
\usepackage{algpseudocode}
\usepackage[hypertexnames=false]{hyperref}
\usepackage{xcolor}
\usepackage{microtype}
\usepackage{cleveref}
\usepackage{setspace}
\usepackage{fancyhdr}
\hypersetup{colorlinks=true,
            linkcolor=blue,
            anchorcolor=blue,
            citecolor=blue}
\usepackage[shortlabels]{enumitem}
\usepackage[round]{natbib}
\newcommand{\R}{\mathbb R}
\newcommand{\E}{\mathbb E}

\newcommand{\N}{\mathcal N}

\newcommand{\wh}{\widehat}

\newcommand{\norm}[1]{\left\lVert #1\right\rVert}

\newcommand{\TV}{\operatorname{TV}}
\newcommand{\KL}{\operatorname{KL}}

\newtheorem{assumption}{Assumption}[section]
\newtheorem{theorem}{Theorem}[section]

\newtheorem{lemma}{Lemma}[section]
\theoremstyle{definition}
\newtheorem{definition}{Definition}[section]
\newtheorem{remark}{Remark}[section]
\usepackage{titletoc}
\newcommand{\clip}{\operatorname{clip}}

\microtypesetup{nopatch=footnote}

\begin{document}

\title{\bf
Diffusion Representation Learning for Semi-Supervised
Nonparametric Estimation and Inference}
\author{
Hao Cheng
\thanks{
School of Mathematics and Statistics, Wuhan University, Wuhan, 430072, China. 
Email: haocheng.math@whu.edu.cn
}  
\and
Lican Kang
\thanks{Institute for Math and AI,  Hubei Key Laboratory of Computational Science, and
School of Artificial Intelligence,
Wuhan University, Wuhan, 430072, China. Email: kanglican@whu.edu.cn }
\and
Cheng Yuan
\thanks{School of Artificial Intelligence,
Wuhan University, Wuhan, 430072, China. Email:   
yuancheng@whu.edu.cn}
\and
Chen Zhong
\thanks{
School of Mathematics and Statistics, Wuhan University, Wuhan, 430072, China. 
Email: zcmath@whu.edu.cn
}
}

\date{}

\maketitle
\begin{abstract}
In this work, we study low dimensional representation learning from abundant high dimensional covariates for statistical estimation and inference with limited labeled data. We propose a diffusion semi-supervised framework that separates representation learning from conditional response modeling. The framework uses abundant unlabeled covariates to learn a low dimensional representation through a diffusion model, and then fits a conditional response diffusion model to labeled data using the learned representation. By using diffusion models for both representation learning and response modeling, we incorporate information from unlabeled data into conditional mean estimation and, for scalar responses, distribution and quantile estimation and prediction interval construction within a common framework. Under the stated conditions, we establish nonasymptotic bounds for the expected joint excess loss and the expected squared encoder error after orthogonal alignment, both of order $\widetilde{\mathcal{O}}(N^{-\frac{\beta_I}{d_W+\beta_I}})$. We track this encoding error through the fitted conditional response law to the statistical quantities estimated from it. The resulting expected squared error bounds are of order $\widetilde{\mathcal{O}}(N^{-\frac{\beta_I}{d_W+\beta_I}}+n^{-\frac{2\beta_{II}}{2\beta_{II}+d_Y+r}})$, where $N$ and $n$ are the unlabeled and labeled sample sizes, $d_W$ and $d_Y$ are the covariate and response dimensions, $r<d_W$ is the representation dimension, and $\beta_I,\beta_{II}>0$ are the respective smoothness indices. With sufficiently many unlabeled observations, the downstream rate is governed by the low dimensional representation, overcoming the curse of dimensionality associated with the original conditioning dimension. We also establish prediction interval error bounds, finite sample marginal coverage guarantees for calibrated intervals, and bounds for the additional Monte Carlo error from generated responses. Experiments on simulated and real data show improved point prediction in most comparisons and illustrate how prediction interval coverage varies with the learned representation.

\end{abstract}


\section{Introduction}\label{sec:introduction}
Many statistical learning problems provide abundant high dimensional covariates but few labeled observations. For example, a database may contain descriptors for many candidate materials, while measuring a property of each material requires an experiment. Similar settings arise when covariates are pretrained embeddings or summaries of repeated measurements. We seek to use the unlabeled covariates to learn a low dimensional representation for estimation and inference. Predicting the conditional mean alone does not describe the uncertainty of a future response: inputs with the same conditional mean may have different variability or tail probabilities \citep{han2022card,tang2025conditional}. Modeling the conditional response distribution allows us to study these features within one framework.

We observe $N$ unlabeled high dimensional covariates $\{W_{0,i}\}_{i=1}^N$ and an independent sample of $n$ labeled pairs $\{(W_i,Y_i)\}_{i=1}^n$, where $W_{0,i}$ and $W_i$ share the same marginal law on $\mathbb R^{d_W}$ and $Y_i\in\mathbb R^{d_Y}$. We seek a representation $E:\mathbb R^{d_W}\to\mathbb R^r$, with $r<d_W$, that can be learned from the unlabeled sample and used for subsequent statistical tasks. We write $\mathcal L(X)$ for the probability law of a random variable $X$ and $\mathcal L(Y| W=w)$ for the conditional law of $Y$ given $W=w$. The conditional response law $P_{Y| W}(\cdot| w)=\mathcal L(Y| W=w)$ supplies the means, distribution functions, quantiles, and other features needed for these tasks. The statistical questions are how accurately the representation can be learned, how its estimation error affects downstream estimation and inference, and when the labeled-sample rate depends on the reduced conditioning dimension $r$.

For statistical estimation and inference, a learned representation should preserve the covariate information relevant to the response. The response task depends on the joint law of $(W,Y)$, whereas an objective based only on covariates depends on their marginal law. Different response mechanisms can share the same $P_W$ while depending on different covariate coordinates \citep{golovnev2019information}. Classical and deep sufficient dimension reduction use labeled pairs to identify representations preserving response information \citep{li1991sliced,cook1998regression,huang2024deep}. In our analysis, encoder identification requires the excess representation learning loss, evaluated at the optimal score for each encoder, to control the squared distance from a population encoder $E^*$ up to orthogonal transformations. Response sufficiency, $Y\perp W| E^*(W)$, ensures that conditioning on this representation preserves the conditional response law.

Existing semi-supervised regression theory illustrates how abundant covariates can improve the estimation of low dimensional structure. \citet{moscovich2017minimax} estimate geodesic distances on an unknown predictor manifold with labeled and unlabeled inputs and use those distances for mean regression. \citet{kimkim2026} learn kernel eigenfeatures from all observed inputs and use labeled data to fit a ridge predictor. Their theory separates operator estimation and input perturbation from labeled regression error and specifies when the labeled sample rate dominates. Their distribution regression application concerns distribution valued predictors observed through finite bags and a scalar regression function of those predictors. Here the conditional response law provides the basis for downstream estimation and inference. We study how the error in learning its conditioning representation enters the resulting statistical guarantees.

In this work, we develop a diffusion semi-supervised framework. We learn representations from unlabeled covariates alone. We jointly fit an encoder $E:\mathbb R^{d_W}\to\mathbb R^r$ and a score network through representation conditioned denoising \citep{mittal2023diffusion}, together with a whitening penalty that encourages the representations to have zero mean and identity covariance \citep{ermolov2021whitening}. Theorem~\ref{thm:main-1} establishes a statistical guarantee for representation learning. Under its identification, stability, and regularity conditions, the expected joint excess loss and the expected squared encoder error after orthogonal alignment are both bounded by $\widetilde{\mathcal{O}}(N^{-\frac{\beta_I}{d_W+\beta_I}})$, where $\beta_I>0$ is the smoothness index for representation learning and $\widetilde{\mathcal{O}}$ suppresses logarithmic factors.
We use the learned representation for downstream estimation and inference. We fix $\widehat E$ and fit a conditional response diffusion model to the independent labeled pairs $(\widehat E(W_i),Y_i)$ \citep{tang2025conditional}. The fitted conditional law supports estimation of distributional functionals, including conditional means and, for scalar responses, distribution functions and fixed level quantiles. By Theorem~\ref{cor:est}, under the stated density and moment conditions and the prescribed diffusion and sampling parameters, we obtain expected squared error bounds of order
$\widetilde{\mathcal{O}}(N^{-\frac{\beta_I}{d_W+\beta_I}}+n^{-\frac{2\beta_{II}}{2\beta_{II}+d_Y+r}}),$
where $\beta_{II}>0$ is the response density smoothness index. These bounds average over the training data and a new covariate. Estimation from $m$ generated responses adds an $\mathcal{O}(m^{-1})$ term.
The first term measures the cost of learning the representation; the second measures the cost of fitting the response model with labeled data. When $N$ is sufficiently large relative to $n$, the second term governs the bound and depends on $d_Y+r$; for scalar responses this dimension is $1+r$. The original covariate dimension $d_W$ remains in the representation learning term. Thus, abundant unlabeled observations can make the representation error small enough for response estimation to benefit from a lower dimensional conditioning input. We connect the representation error to these downstream guarantees through bounds for the conditional score and the sampled law \citep{chen2023sampling}.
We also study downstream statistical inference. Based on the same fitted conditional model, we construct prediction intervals and establish their error and coverage guarantees in Theorem~\ref{cor:est}. The interval and conditional coverage error bounds hold under the stated regularity conditions. Finite sample marginal coverage uses exchangeable calibration and test pairs that are independent of training \citep{lei2018distributionfree,romano2019conformalized}.

Furthermore, we evaluate the proposed framework through simulation studies and real data experiments. We compare principal component analysis (PCA), reconstruction autoencoders (AE), diffusion representation learning (DRL), and our encoder, using the same family of conditional diffusion response estimators. The three simulation models provide known conditional variances, including a model with covariate dependent variance. We report test root mean squared error (RMSE) and prediction interval coverage probability (PICP) for basic quantile (BQ), conformal mean (CM), and conformal quantile (CQ) intervals at the nominal 95\% level. Results are averaged over three random seeds. Across the six simulation settings formed by the models and representation dimensions, our method attains the lowest or joint-lowest mean RMSE in five settings. The comparison of learned representations on YearPredictionMSD and Protein Structure examines how point prediction and interval coverage depend on the choice of representation and its dimension. Comparisons with virtual adversarial training (VAT) and Mean Teacher on Superconductivity and Protein Structure assess point prediction against methods that also use unlabeled covariates.

\subsection{Contributions}

The main contributions of this work are summarized as follows.

\begin{itemize}
\item 
We study semi-supervised nonparametric estimation and inference using diffusion models to learn representations from unlabeled covariates for conditional response modeling with labeled data.  
For representation learning, we bound the expected joint excess loss and the expected squared encoder error after orthogonal alignment. The analysis separates sampling, network approximation, and whitening contributions to the representation learning error.

\item We establish downstream estimation and statistical inference guarantees that account for the learned representation. The estimation bounds separate representation error from a labeled sample term depending on the reduced conditioning dimension. We derive error bounds for conditional distribution functionals and prediction intervals, together with coverage guarantees under the stated regularity and calibration conditions. The analysis also accounts for the Monte Carlo error from finitely many generated responses. Experiments on simulated and real data evaluate how the learned representation affects point prediction and the accuracy of prediction intervals.
\end{itemize}

\subsection{Related Work}\label{sec:related_work}

We review related work on semi-supervised regression, diffusion representation learning, conditional distribution estimation, and statistical inference and prediction.

\paragraph{Semi-supervised regression.}
Semi-supervised regression uses unlabeled covariates to estimate structure that can help learn the response relationship. Manifold regularization incorporates the geometry of the marginal covariate distribution into a function penalty \citep{belkin2006manifold}. Finite sample analyses identify classes of problems in which learning the manifold from unlabeled observations reduces label requirements \citep{niyogi2013manifold}. Geometric methods exploit smoothness of a regression function on the predictor space. \citet{moscovich2017minimax} construct a graph from labeled and unlabeled observations, approximate manifold geodesic distances by shortest path distances, and use these distances in nearest neighbor regression. Under their manifold assumptions, sufficiently many unlabeled observations allow the estimator to attain the mean squared error rate for a known manifold. \citet{qiu2024semi} extend this approach to metric space valued responses through graph-based kernel and nearest neighbor estimation of conditional Fr\'echet means. Unlabeled observations can also enter a regression procedure through regularization. \citet{ding2025sobolev} use them to estimate a Sobolev penalty and study neural estimation of both the regression function and its derivatives. These approaches use covariate information to improve the estimation of a regression function or a conditional Fr\'echet mean.

A related line learns a representation for the response task. Sliced inverse regression and subsequent sufficient dimension reduction methods use labeled observations to identify a subspace preserving the conditional response distribution \citep{li1991sliced,cook1998regression}. Deep dimension reduction extends this idea to nonlinear mappings through an objective based on conditional independence \citep{huang2024deep}. In deep semi-supervised regression, uncertainty consistent variational model ensembling improves pseudo labels and weights them using predictive uncertainty \citep{dai2023uncertainty}. Spectral seriation recovers ordinal relationships among unlabeled observations for contrastive regression \citep{dai2023semisupervised}, while RankUp combines an auxiliary ranking classifier with regression distribution alignment \citep{huang2024rankup}. These methods incorporate the response task into feature learning through labels, pseudo labels, or recovered rankings. Our representation is learned from unlabeled covariates before fitting the response model, with response sufficiency providing the connection between representation learning and response modeling. \citet{kimkim2026} learn spectral features from observed inputs and fit ridge regression on labeled pairs. Under their eigenvalue decay and regularity conditions, they recover the oracle feature rate when operator estimation and input perturbation errors are negligible.

\paragraph{Diffusion representation learning.}
Diffusion models estimate denoising functions or time dependent scores to reverse a sequence of perturbations \citep{ho2020denoising,song2021score}. The connection between denoising and score matching for smoothed data distributions was established by \citet{vincent2011connection}. The denoising task also provides a way to learn representations from unlabeled inputs. Diffusion autoencoders combine a semantic encoder with a diffusion decoder that represents remaining stochastic detail, allowing reconstruction and manipulation of images \citep{preechakul2022diffusion}. \citet{mittal2023diffusion} condition denoising score matching on a representation of the clean input. Changing the noise level changes the information supplied by the perturbed observation and the information that the representation must retain. InfoDiffusion regularizes mutual information between observed and latent variables to encourage use of the representation by an expressive decoder \citep{wang2023infodiffusion}. More recent constructions vary the bottleneck and the encoding process. SODA combines a compact representation with novel view generation \citep{hudson2024soda}, while generalized encoding decoding diffusion jointly trains parameterized encoders and decoders for generation, reconstruction, and representation \citep{liu2024unified}. Component ablations further examine how denoising architectures and training choices affect self-supervised representation quality \citep{chen2025deconstructing}. These methods evaluate representations through reconstruction, semantic editing, or predictive tasks.

Our representation learning procedure uses representation conditioned denoising with a whitening penalty. Whitening is used in self-supervised learning to discourage collapsed representations \citep{ermolov2021whitening}. The penalty is invariant under orthogonal transformations. In the present application, the learned representation becomes the conditioning variable for a response distribution estimator. Its usefulness therefore depends on how accurately it can be learned from unlabeled covariates and which response information it preserves. This connects the denoising objective to statistical estimation and inference.

\paragraph{Conditional distribution estimation.}
Conditional density estimation can be formulated directly through density ratios or basis expansions. \citet{sugiyama2010conditional} fit the conditional density through least-squares density ratio estimation, while FlexCode estimates the coefficients of a response density expansion using regression \citep{izbicki2017converting}. Diffusion models have also been studied as nonparametric distribution estimators. \citet{oko2023diffusion} establish near minimax rates in total variation and first order Wasserstein distance over Besov classes by controlling score approximation and estimation. \citet{zhang2024minimax} use kernel score estimation and early stopping to obtain near-minimax guarantees for sub-Gaussian Sobolev densities of smoothness at most two, while allowing the density to vanish. \citet{chen2023sampling} analyze reverse sampling under integrated squared score error and quantify the effect of discretization. These results connect estimation of a score to approximation of the generated distribution. For supervised prediction, classification and regression diffusion models combine a pretrained conditional mean estimator with response diffusion to capture non-Gaussian and multimodal conditional laws \citep{han2022card}. Engression learns a neural conditional generator using an energy score objective and studies extrapolation under preadditive noise models \citep{shen2024engression}. \citet{tang2025conditional} formulate conditional diffusion as distribution regression from observed predictor-response pairs. They establish minimax total variation rates for smooth conditional densities and Wasserstein rates that depend on intrinsic dimensions under manifold structure. Deep Bootstrap learns the response distribution conditional on observed covariates, generates responses at those covariates, and studies the resulting regression and bootstrap procedures \citep{chang2026deepbootstrap}. Conditional diffusion is also used to estimate reward and transition laws for offline value estimation \citep{chen2026}. These applications share a construction in which an observed covariate is supplied to the conditional generative model.

Our setting additionally involves a conditioning variable estimated from an unlabeled sample. The learned encoder affects the inputs used to fit the response score and to generate responses at a new covariate. Its estimation error must therefore be considered together with the finite labeled sample and the approximation of reverse diffusion. Our framework tracks these errors through downstream estimation and inference, relating the statistical guarantees to both unlabeled and labeled sample sizes. The learned representation determines the dimension of the conditioning input, while predictive sufficiency determines whether conditioning on the representation preserves the original response law.

\paragraph{Statistical inference and prediction.}
An estimated conditional distribution can be used to construct prediction sets that adapt to the response law. Quantile regression forests estimate conditional distributions and quantiles using forest weights \citep{meinshausen2006quantile}. Deep quantile regression also accommodates covariate shift through estimated density ratio weights \citep{feng2024deep}. \citet{lei2014distribution} combine conditional density estimation with conformal prediction. \citet{lei2018distributionfree} develop full and split conformal procedures that provide finite sample marginal coverage with general regression estimators. Distributional conformal prediction constructs conformity scores from estimated conditional ranks \citep{chernozhukov2021distributional}. Conditional histogram methods adapt intervals to skewed response distributions \citep{sesia2021histograms}, and conformalized quantile regression adjusts estimated lower and upper quantiles using a calibration sample \citep{romano2019conformalized}. The conditional model supplies information about local variation and distributional shape, and calibration uses the associated conformity scores to determine the final prediction set.
Generative inference also uses conditional diffusion draws to estimate conditional means and assess their uncertainty \citep{jiao2025model}. Our framework learns the conditioning representation from unlabeled covariates before fitting the response model. We track how representation learning error affects downstream statistical estimation and inference, with guarantees under the stated regularity and calibration conditions. The resulting analysis connects representation learning to both estimation accuracy and predictive uncertainty quantification.

\subsection{Paper Organization}
The rest of this paper is organized as follows.
Section~\ref{sec:preliminaries} introduces diffusion and the network classes. Section~\ref{sec:method} describes representation learning, conditional modeling, and the resulting statistical procedures. Section~\ref{sec:theory} presents the guarantees for representation learning and downstream estimation and inference. Section~\ref{sec:proof-sketches} explains the error decompositions and intermediate bounds used in the analysis. Section~\ref{sec:numerical} reports simulation and real data experiments, and Section~\ref{sec:discussion} concludes. Detailed proofs and auxiliary results are collected in the appendix.

\section{Preliminaries}\label{sec:preliminaries}
We introduce the notation, diffusion process, function classes, and probability metrics used in the analysis.
\subsection{Notation}\label{sec:notation}
Throughout this paper, we let $\mathbb N_0$ and $\mathbb N$ denote the nonnegative and positive
integers. For $a,b\in\R$, write $a\vee b=\max\{a,b\}$ and
$a\wedge b=\min\{a,b\}$; $\lceil a\rceil$ and $\lfloor a\rfloor$ denote
the ceiling and floor of $a$. For $x=(x_1,\ldots,x_d)^\top\in\R^d$ and $1\le p<\infty$, define
$\|x\|_p=(\sum\limits_{j=1}^d|x_j|^p)^{1/p}$ and
$\|x\|_\infty=\max\limits_{1\le j\le d}|x_j|$.
For matrices, $\|\cdot\|_{\mathrm{op}}$ and $\|\cdot\|_{\mathrm F}$
denote the operator and Frobenius norms. For a measurable
$f:\mathcal X\to\R^q$ and a probability measure $P$ on $\mathcal X$, set
$\|f\|_{L_p(P)}=(\int_{\mathcal X}\|f(x)\|_2^p dP(x))^{1/p}$ and
$\|f\|_\infty=\sup\limits_{x\in\mathcal X}\|f(x)\|_\infty$. For nonnegative quantities $a,b$, write $a\lesssim b$ or $a=O(b)$ if
$a\le Cb$ for a constant $C>0$. The relations
$a\gtrsim b$ and $a=\Omega(b)$ mean $b\lesssim a$, and $a\asymp b$ means
both bounds hold. The notation $\widetilde O$ suppresses logarithmic factors.

\subsection{Ornstein--Uhlenbeck Diffusion}

For a random vector $X_0\in\R^d$, consider the Ornstein--Uhlenbeck process
$$dX_t=-X_t dt+\sqrt2 dB_t,\qquad m_t=e^{-t},\qquad \sigma_t^2=1-e^{-2t},$$
where $B_t$ is a standard $d$-dimensional Brownian motion. At each time,
its transition law has the Gaussian representation
$$X_t=m_tX_0+\sigma_tG,\qquad G\sim\N(0,I_d),\qquad G\perp X_0.$$
This representation is used to generate training perturbations. We fix
$0<T_0<T<\infty$ and sample diffusion times uniformly from $[T_0,T]$.
Let $Z$ be a conditioning variable associated with $X_0$, independent of the
Brownian noise, and kept during diffusion. For $t>0$, write
$p_t(x| z)$ for the conditional density of $X_t$ and
$v^*(t,x,z)=\nabla_x\log p_t(x| z)$ for its score. Using Gaussian convolution, we obtain
$$v^*(t,X_t,Z)=\E\left[-\frac{G}{\sigma_t} | t,X_t,Z\right].$$
By conditional least-squares projection, we obtain
$$\E\left\|v(t,X_t,Z)+\frac{G}{\sigma_t}\right\|_2^2-\E\left\|v^*(t,X_t,Z)+\frac{G}{\sigma_t}\right\|_2^2=\E\left\|v(t,X_t,Z)-v^*(t,X_t,Z)\right\|_2^2.$$
The identity shows that excess denoising loss equals squared score error, providing the population target for each training loss below. It applies to deterministic representations $Z=E(X_0)$ even when the undiffused conditional law of $X_0| Z$ is singular.
With reverse time $u=T-t$, the conditional reverse process satisfies
$$d\widetilde X_u=\{\widetilde X_u+2v^*(T-u,\widetilde X_u,z)\} du+\sqrt2 d\overline B_u,\qquad 0\le u\le T-T_0,$$
initialized at $\mathcal L(\widetilde X_0)=p_T(\cdot| z)$.
Its endpoint has law $p_{T_0}(\cdot| z)$. Computation replaces the score
by an estimate and the initial law by $\N(0,I_d)$.
On a grid $0=u_0<\cdots<u_J=T-T_0$, let $h_k=u_{k+1}-u_k$ and
$h=\max_kh_k$. For an estimated score $\widehat v$, we use the Euler--Maruyama (EM) update
$$\widehat X_{k+1}=\widehat X_k+h_k\{\widehat X_k+2\widehat v(T-u_k,\widehat X_k,z)\}+\sqrt{2h_k} G_k,$$
where $\widehat X_0\sim\N(0,I_d)$ and the $G_k\sim\N(0,I_d)$ are
independent. The four sources of error are score estimation, replacement of the terminal law by a Gaussian, stopping the reverse process before time zero, and time discretization. Evaluating functionals from finitely many generated trajectories adds Monte Carlo error.

\subsection{Deep Neural Networks} \label{section:ReLU-DNNs}
We consider feedforward neural networks with the rectified linear unit (ReLU) activation $\rho(u)=\max\{u,0\}$, applied componentwise. Let $\boldsymbol{p}=(p_0,\ldots,p_{\mathcal{D}+1})$ specify an architecture with $\mathcal{D}$ hidden layers, input dimension $p_0=d_{\mathrm{in}}$, and output dimension $p_{\mathcal{D}+1}=d_{\mathrm{out}}$. The corresponding network function is
\[
f_{\boldsymbol{\eta}}(z)=\mathcal{T}_{\mathcal{D}}\circ\rho\circ\mathcal{T}_{\mathcal{D}-1}\circ\cdots\circ\rho\circ\mathcal{T}_0(z),\qquad z\in\mathbb{R}^{d_{\mathrm{in}}},
\]
where
\[
\mathcal{T}_{\ell}(z)=\mathbf{A}_{\ell}z+\boldsymbol{c}_{\ell},\qquad \mathbf{A}_{\ell}\in\mathbb{R}^{p_{\ell+1}\times p_{\ell}},\qquad \boldsymbol{c}_{\ell}\in\mathbb{R}^{p_{\ell+1}},\qquad \ell=0,\ldots,\mathcal{D}.
\]
The weights and biases are collected in $\boldsymbol{\eta}=((\mathbf{A}_0,\boldsymbol{c}_0),\ldots,(\mathbf{A}_{\mathcal{D}},\boldsymbol{c}_{\mathcal{D}}))$. Define
\[
\|\boldsymbol{\eta}\|_0=\sum_{\ell=0}^{\mathcal{D}}\left(\|\operatorname{vec}(\mathbf{A}_{\ell})\|_0+\|\boldsymbol{c}_{\ell}\|_0\right),\qquad \|\boldsymbol{\eta}\|_\infty=\max_{0\le\ell\le\mathcal{D}}\left\{\|\operatorname{vec}(\mathbf{A}_{\ell})\|_\infty,\|\boldsymbol{c}_{\ell}\|_\infty\right\},
\]
where $\operatorname{vec}$ denotes matrix vectorization. The width and size of the network are $\mathcal{W}=\max_{1\le\ell\le\mathcal{D}}p_\ell$ and $\mathcal{S}=\|\boldsymbol{\eta}\|_0$, respectively. Throughout the analysis, the network parameters and outputs are restricted by
\[
\|\boldsymbol{\eta}\|_\infty\le\mathcal{B},\qquad \max_{1\le j\le d_{\mathrm{out}}}\sup_{z\in[0,1]^{d_{\mathrm{in}}}}|f_{\boldsymbol{\eta},j}(z)|\le F,
\]
where $f_{\boldsymbol{\eta},j}$ denotes the $j$th coordinate of $f_{\boldsymbol{\eta}}$, and $\mathcal{B},F>0$ are the parameter and output bounds.

\begin{definition}[Total Variation Distance]
For probability measures $P$ and $Q$ on $\mathcal{X}\subseteq\mathbb{R}^d$, their total variation distance is
\[
\TV(P,Q)=\sup_{A\in\mathcal{B}(\mathcal{X})}\left|P(A)-Q(A)\right|.
\]
This distance also admits the dual representation
\[
\TV(P,Q)=\frac{1}{2}\sup_{\substack{\|f\|_{\infty,\mathcal{X}}\leq1}}
\left|\int_{\mathcal{X}}f(x)P(dx)-\int_{\mathcal{X}}f(x)Q(dx)\right|,
\]
where $\|f\|_{\infty,\mathcal{X}}:=\sup_{x\in\mathcal{X}}|f(x)|$ and the supremum ranges over measurable functions $f:\mathcal{X}\to\mathbb{R}$.
\end{definition}

\begin{definition}[Covering Number]
Consider a semi-metric space $(\mathcal{F},\rho)$. For $\delta>0$, the covering number $\mathcal{N}(\mathcal{F},\delta,\rho)$ is the smallest number of $\rho$-balls of radius $\delta$, centered in $\mathcal{F}$, whose union covers $\mathcal{F}$. Formally,
\[
\mathcal{N}(\mathcal{F},\delta,\rho)
=\inf\biggl\{m\in\mathbb{N} \bigg|\
\exists f_1,f_2,\dots,f_m\in\mathcal{F},\text{ such that }
\forall f\in\mathcal{F},\min_{1\le i\le m}\rho(f,f_i)\leq\delta\biggr\}.
\]
\end{definition}

\begin{definition}[H{\"o}lder Class]\label{def:holder}
For $\beta>0$ with $\beta=k+\alpha$, where $k\in\mathbb{N}_0$, $\alpha\in(0,1]$, and $d\in\mathbb{N}$, define the H{\"o}lder class $\mathcal{H}^{\beta}(\mathbb{R}^d,K)$ by
\[
\mathcal{H}^{\beta}(\mathbb{R}^d,K):=\left\{f:\mathbb{R}^d\to\mathbb{R}:\max_{\|\nu\|_1\le k}\|\partial^\nu f\|_\infty\le K,\max_{\|\nu\|_1=k}\sup_{x\ne y}\frac{|\partial^\nu f(x)-\partial^\nu f(y)|}{\|x-y\|^\alpha}\le K\right\}.
\]
For the domain $[0,1]^d\subseteq\mathbb{R}^d$, write
\[
\mathcal{H}^{\beta}:=\left\{f:[0,1]^d\to\mathbb{R}:f\in\mathcal{H}^{\beta}(\mathbb{R}^d,K)\right\}.
\]
\end{definition}

\begin{remark}
When the regularity with respect to time, response, and representation differs,
the isotropic H\"older class may be replaced by an anisotropic H\"older class.
The raw network input dimension is $1+d_Y+r$.  In Section~\ref{sec:theory},
analytic dependence on diffusion time is approximated at logarithmic cost, so
the polynomial part of the nonparametric rate depends on the geometric
state--conditioning dimension $d_Y+r$, rather than $1+d_Y+r$.
\end{remark}

\section{Methodology}\label{sec:method} 
Our method uses two diffusion models in sequence. The first learns a low dimensional representation from unlabeled covariates. The second uses labeled observations to estimate the conditional response law given that representation. We use this law to estimate conditional functionals and construct prediction intervals.
Let $\mathbb D_Y=\{(W_i,Y_i)\}_{i=1}^n$ be the labeled sample, and let $\mathbb D_W=\{W_{0,i}\}_{i=1}^N$ be an independent sample. The covariates $W_i$ and $W_{0,i}$ have the same marginal law. We jointly fit an encoder $\widehat E:\mathbb R^{d_W}\to\mathbb R^r$ and a score network by denoising covariates at different noise levels. A whitening penalty regularizes the mean and covariance of the representation. The fitted score also defines a sampler for examining which covariate information the representation retains.
With the fitted encoder, we map each labeled covariate to $\widehat Z_i=\widehat E(W_i)$ and estimate the conditional score of a forward diffused response given $\widehat Z_i$. At a new covariate value $w$, we use the fitted reverse sampler conditioned on $\widehat E(w)$ to generate draws from
\[\widehat Q_{n,N}(\cdot| w)=\widehat Q_n\{\cdot|\widehat E(w)\}.\]
We denote this fitted law by $\widehat P(\cdot| w)$ in \eqref{eq:final-conditional-law}. It provides conditional means, distribution functions, quantiles, and tail probabilities, which we can also estimate from generated responses. For scalar responses, the fitted quantiles define a central prediction interval.
Three sources contribute to the conditional law estimation error: learning the representation, fitting the response score from labeled observations, and approximating reverse diffusion. Section~\ref{sec:theory} bounds their contributions. Estimating conditional functionals from finitely many generated responses adds Monte Carlo error.

\subsection{Diffusion Representation Learning}\label{sec:stage1} 
The unlabeled covariate sample $\mathbb D_W=\{W_{0,i}\}_{i=1}^{N}$ consists of independent draws from $p_0$ at diffusion time zero. The encoder $E_\phi:\R^{d_W}\to\R^r$ maps $W_0$ to $Z=E_\phi(W_0)$, with $r\ll d_W$. We train the representation through the conditional denoising objective \citep{mittal2023diffusion,preechakul2022diffusion,wang2023infodiffusion}.
We train the encoder jointly with a conditional score network $b_\theta:[T_0,T]\times\R^{d_W}\times\R^r\to\R^{d_W}$, where $0<T_0<T<\infty$. The positive cutoff $T_0$ avoids possible singular behavior of the score target at time zero. For an encoder $E$, the network estimates the score of the diffused covariates conditional on $E(W_0)$. By optimizing over $E$, we learn the representation used in this denoising task.
The whitening penalty in \eqref{eq:whitening-regularizer} discourages constant encodings by encouraging zero mean and identity covariance \citep{ermolov2021whitening}. At the population level, encoders carrying the same conditioning information have the same optimal denoising risk. Because whitening is invariant under orthogonal changes of coordinates, we measure encoding error after orthogonal alignment.

\paragraph{Diffusion model and encoding.}
For an encoder $E$, let $Z=E(W_0)$ with $W_0\sim p_0$. We keep $Z$ constant during the forward diffusion
$$\mathrm dW_t=-W_t \mathrm dt+\sqrt{2} \mathrm dB_t,~~0\le t\le T,$$
where $B_t$ is a standard $d_W$-dimensional Brownian motion independent of $W_0$. Given $W_0=w_0$, the transition density $q_t(\cdot| w_0)$ is Gaussian with mean $m_tw_0$ and covariance $\sigma_t^2I_{d_W}$. Given $Z=z$, write $p_t^E(\cdot| z)$ for the density of $W_t$. Its score is $b_E^*(t,w,z)=\nabla_w\log p_t^E(w| z)$. For the target encoder $E^*$, we write $b^*=b_{E^*}^*$.
Conditional on $Z=z$, the reverse process starts from $W_T^R\sim p_T^E(\cdot| z)$ and satisfies
\begin{equation}\label{eq:stage1-reverse-sde}
\mathrm dW_t^R=\bigl(-W_t^R-2b_E^*(t,W_t^R,z)\bigr) \mathrm dt+\sqrt{2} \mathrm dB_t^R,
\end{equation}
where $t$ runs backward from $T$ to $T_0$. In increasing time $u=T-t$, the process $\widetilde W_u=W_{T-u}^R$ has drift $\widetilde W_u+2b_E^*(T-u,\widetilde W_u,z)$ and endpoint density $p_{T_0}^E(\cdot| z)$.
To estimate $b_E^*$, draw $t\sim\operatorname{Unif}[T_0,T]$ and $U\sim\mathcal N(0,I_{d_W})$ independently of each other and of $W_0$. For the training perturbation $W_t=m_tW_0+\sigma_tU$, the Gaussian transition score is $\nabla_w\log q_t(W_t| W_0)=-\frac{U}{\sigma_t}$. We use the population denoising risk
$$\mathcal R_I(b,E)=\E\left\|b(t,W_t,E(W_0))+\frac{U}{\sigma_t}\right\|_2^2.$$

\paragraph{Training objective.}
Let $\mathbb D_1$ denote the unlabeled covariate sample together with its perturbations. For each $i$, draw $m_1$ independent copies $(t_{ij},U_{ij})$ of $(t,U)$, independently across observations and of $\mathbb D_W$. Set $W_{t_{ij},i}=m_{t_{ij}}W_{0,i}+\sigma_{t_{ij}}U_{ij}$. The empirical denoising risk is
$$\widehat{\mathcal R}_I(b,E)=\frac{1}{Nm_1}\sum_{i=1}^{N}\sum_{j=1}^{m_1}\left\|b(t_{ij},W_{t_{ij},i},E(W_{0,i}))+\frac{U_{ij}}{\sigma_{t_{ij}}}\right\|_2^2.$$
For $Z_i=E(W_{0,i})$, let $\overline Z_E=\frac{1}{N}\sum_i Z_i$ and $\widehat\Sigma_E=\frac{1}{N}\sum_i(Z_i-\overline Z_E)(Z_i-\overline Z_E)^\top$. Define the population and empirical whitening penalties by
\begin{equation}\label{eq:whitening-regularizer}
\mathcal P(E)=\|\E E(W_0)\|_2^2+\|\operatorname{Cov}(E(W_0))-I_r\|_{\mathrm F}^2,~~ \widehat{\mathcal P}(E)=\|\overline Z_E\|_2^2+\|\widehat\Sigma_E-I_r\|_{\mathrm F}^2.
\end{equation}
For a $\lambda\ge0$, the population objective is
$$\mathcal L_I(b,E)=\mathcal R_I(b,E)+\lambda\mathcal P(E).$$
Over the score and encoder classes $\mathcal F_b$ and $\mathcal E$ specified in Section~\ref{sec:theory-stage1}, we take a measurable exact empirical minimizer
$$(\widehat b,\widehat E)\in\operatorname*{arg min}_{(b,E)\in\mathcal F_b\times\mathcal E}\bigl(\widehat{\mathcal R}_I(b,E)+\lambda\widehat{\mathcal P}(E)\bigr).$$

\paragraph{Reverse sampling.}
For a covariate $w$, we set $z=\widehat E(w)$ and use the fitted score $\widehat b$ in \eqref{eq:stage1-reverse-sde}. In increasing time $s=T-t$, the resulting process starts from $\widehat W_0\sim\mathcal N(0,I_{d_W})$ and satisfies
$$\mathrm d\widehat W_s=\bigl[\widehat W_s+2\widehat b(T-s,\widehat W_s,z)\bigr] \mathrm ds+\sqrt{2} \mathrm dB_s,~~s\in[0,T-T_0].$$
On a grid $0=s_0<s_1<\cdots<s_J=T-T_0$ with $\Delta_k=s_{k+1}-s_k$, the EM update is
$$\widehat W_{s_{k+1}}=\widehat W_{s_k}+\Delta_k\bigl[\widehat W_{s_k}+2\widehat b(T-s_k,\widehat W_{s_k},z)\bigr]+\sqrt{2\Delta_k} G_k,$$
where $G_0,\ldots,G_{J-1}\overset{\mathrm{i.i.d.}}{\sim}\mathcal N(0,I_{d_W})$ are independent of $\widehat W_0$ and the training data. This optional sampler returns $\widehat W_{s_J}$ as a draw from the discretized conditional model, allowing us to examine what can be reconstructed from $z$.
Algorithm~\ref{alg:unsupervised-diffusion-representation} summarizes the representation learning procedure.

\begin{algorithm}[H]
\caption{Unsupervised diffusion representation learning.}
\label{alg:unsupervised-diffusion-representation}
\begin{algorithmic}[1]
\Require Unlabeled covariate sample $\{W_{0,i}\}_{i=1}^{N}$, dimension $r$, time interval $[T_0,T]$, perturbation count $m_1$, regularization parameter $\lambda$, score network class $\mathcal F_b$, and encoder class $\mathcal E$.
\State Initialize $(b,E)\in\mathcal F_b\times\mathcal E$.
\While{the training criterion has not converged}
    \State Draw a minibatch $\mathcal I\subset\{1,\ldots,N\}$.
    \For{each $i\in\mathcal I$}
        \For{$j=1,\ldots,m_1$}
            \State Draw $t_{ij}\sim\operatorname{Unif}[T_0,T]$ and $U_{ij}\sim\N(0,I_{d_W})$ independently.
            \State Construct $W_{t_{ij},i}=m_{t_{ij}}W_{0,i}+\sigma_{t_{ij}}U_{ij}$.
        \EndFor
        \State Compute $Z_i=E(W_{0,i})$.
    \EndFor
    \State Jointly update $b$ and $E$ using the objective
    {$$\frac{1}{|\mathcal I|m_1}\sum_{i\in\mathcal I}\sum_{j=1}^{m_1}\left\|b(t_{ij},W_{t_{ij},i},Z_i)+\frac{U_{ij}}{\sigma_{t_{ij}}}\right\|_2^2+\lambda\widehat{\mathcal P}_{\mathcal I}(E).$$}
\EndWhile
\State Set $\wh E=E$ and $\wh Z_i=\wh E(W_{0,i})$, $i=1,\ldots,N$.
\Ensure Estimated encoder $\wh E$ and representations $\{\wh Z_i\}_{i=1}^{N}$.
\end{algorithmic}
\end{algorithm}

In Algorithm~\ref{alg:unsupervised-diffusion-representation}, we draw fresh perturbations and compute $\widehat{\mathcal P}_{\mathcal I}(E)$, the empirical whitening penalty in \eqref{eq:whitening-regularizer}, on minibatch $\mathcal I$. The analysis in Section~\ref{sec:theory-stage1} uses the empirical objective on $\mathbb D_1$ with the full sample penalty in \eqref{eq:whitening-regularizer}.

\subsection{Conditional Diffusion for  Estimation and Inference}
\label{sec:stage2}

We next study how to use the representation learned from unlabeled covariates to estimate the conditional response distribution. Holding the fitted encoder $\widehat E$ fixed, we fit a conditional diffusion model to the pairs $(\widehat E(W_i),Y_i)$ in the labeled sample $\mathbb D_Y$, which is independent of $\mathbb D_1$. We use the fitted distribution to estimate the conditional mean and, for scalar responses, to estimate distribution functions and quantiles and construct prediction intervals.

\paragraph{Diffusion process.}
Starting from $Y_0=Y$, the forward diffusion 
$$\mathrm dY_t=-Y_t \mathrm dt+\sqrt{2} \mathrm dB_t^Y$$ has transition
$Y_t=m_tY+\sigma_tU,~~U\sim\mathcal N(0,I_{d_Y}).$
Let $p_t(\cdot| z)$ be the density of $Y_t$ given $E^*(W)=z$, with score $s^*(t,y,z)=\nabla_y\log p_t(y| z)$. In reverse time $u=T-t$, the process runs from $p_T(\cdot| z)$ to $p_{T_0}(\cdot| z)$ according to
$$\mathrm d\widetilde Y_u=\bigl[\widetilde Y_u+2s^*(T-u,\widetilde Y_u,z)\bigr] \mathrm du+\sqrt{2} \mathrm d\overline B_u^Y,~~0\le u\le T-T_0.$$
\paragraph{Training objective.}
With $t$ drawn uniformly on $[T_0,T]$ and $U$ drawn from $\mathcal N(0,I_{d_Y})$, the denoising loss and its population risk are
$$\ell_{II}(s,E;w,y)=\E_{t,U}\left\|s(t,m_ty+\sigma_tU,E(w))+\frac{U}{\sigma_t}\right\|_2^2,~~\mathcal R_{II}(s,E)=\E\ell_{II}(s,E;W,Y).$$
The sample risk is $\mathcal R_{II,\mathbb D_Y}(s,\widehat E)=\frac{1}{n}\sum_{i=1}^{n}\ell_{II}(s,\widehat E;W_i,Y_i)$. For each observation $i$, draw $m_2$ such pairs $(t_{ij},U_{ij})$ and set $Y_{t_{ij},i}=m_{t_{ij}}Y_i+\sigma_{t_{ij}}U_{ij}$. On the augmented sample $\mathbb D_2$, we fit the score by minimizing the empirical risk
$$\widehat s\in\operatorname*{arg min}_{s\in\mathcal S}\widehat{\mathcal R}_{II}(s,\widehat E):=\frac{1}{nm_2}\sum_{i=1}^{n}\sum_{j=1}^{m_2}\left\|s(t_{ij},Y_{t_{ij},i},\widehat E(W_i))+\frac{U_{ij}}{\sigma_{t_{ij}}}\right\|_2^2.$$
Here $\mathcal S$ is a class of ReLU DNNs.
\paragraph{Reverse sampling.}
For a new $w$, initialize $\widehat Y_0\sim\mathcal N(0,I_{d_Y})$. On a grid $0=u_0<\cdots<u_J=T-T_0$ with $h_k=u_{k+1}-u_k$, use the EM update
$$\widehat Y_{u_{k+1}}=\widehat Y_{u_k}+h_k\bigl[\widehat Y_{u_k}+2\widehat s(T-u_k,\widehat Y_{u_k},\widehat E(w))\bigr]+\sqrt{2h_k} G_k,$$
where $G_k\overset{\mathrm{i.i.d.}}{\sim}\mathcal N(0,I_{d_Y})$. For a Borel set $A$, the fitted conditional probability is
\begin{equation}\label{eq:final-conditional-law}
\widehat P(A| w)=\mathbb P(\widehat Y_{u_J}\in A|\mathbb D_1,\mathbb D_2).
\end{equation}
Repeating the sampler $m$ times produces $Y^{(1)},\ldots,Y^{(m)}$ from $\widehat P(\cdot| w)$.

\paragraph{Conditional estimation and inference.}
For a $w$, draws $Y^{(1)},\ldots,Y^{(m)}$ from $\widehat P(\cdot| w)$ in \eqref{eq:final-conditional-law} let us estimate the following features of the conditional response distribution.

\begin{enumerate}[label=(\arabic*)]
\item \emph{Conditional distribution functions.} For scalar $Y$, we estimate $F(y| w)=\mathbb P(Y\le y| W=w)$ by
$$\widehat F(y| w)=\widehat P((-\infty,y]| w),~~\widehat F_m(y| w)=\frac{1}{m}\sum_{b=1}^{m}\mathbf 1_{\{Y^{(b)}\le y\}}.$$

\item
\emph{Conditional distribution functionals.} For a functional $f$, the estimators of $f(P(\cdot| w))$ are $f(\widehat P(\cdot| w))$ and $f(\widehat P_m(\cdot| w))$, where $\widehat P_m(\cdot| w)=\frac{1}{m}\sum_{b=1}^m\delta_{Y^{(b)}}$.

\begin{itemize}
\item \emph{Conditional means.} We estimate $\mu(w)=\mathbb{E}(Y| W=w)$ by
$$\widehat\mu(w)=\int y \widehat P(\mathrm dy| w),~~\widehat\mu_m(w)=\frac{1}{m}\sum_{b=1}^{m}Y^{(b)}.$$

\item \emph{Conditional quantiles.} For scalar $Y$ and $0<p<1$, we estimate $q_p(w)=F^{-1}(p| w)$ by
\begin{equation}\label{eq:conditional-quantile-mc}
\widehat q_p(w)=\widehat F^{-1}(p| w),~~\widehat q_{p,m}(w)=\widehat F_m^{-1}(p| w).
\end{equation}
Here the inverses are generalized inverses. If $Y_{(1)}(w)\le\cdots\le Y_{(m)}(w)$ are the ordered generated responses at $w$, then $\widehat q_{p,m}(w)=Y_{(\lceil mp\rceil)}(w)$ for $0<p<1$.
\end{itemize}

\item \emph{Conditional prediction intervals.} For $0<\alpha<1$, the fitted central prediction interval and its Monte Carlo approximation are
$$\widehat C_{1-\alpha}(w)=\bigl[\widehat q_{\frac{\alpha}{2}}(w),\widehat q_{1-\frac{\alpha}{2}}(w)\bigr],~~\widehat C_{1-\alpha,m}(w)=\bigl[\widehat q_{\frac{\alpha}{2},m}(w),\widehat q_{1-\frac{\alpha}{2},m}(w)\bigr].$$
\item \emph{Conformal prediction intervals.} For $\frac{1}{n'+1}\le\alpha<1$, we construct the following intervals from $n'$ calibration pairs \cite[Sections~3--4]{romano2019conformalized}.
\begin{itemize}
\item \emph{Conditional mean.} For $i=1,\ldots,n'$, the calibration score is $\lvert Y_i'-\widehat\mu(W_i')\rvert$. The prediction interval at $w$ is 
$$
\bigl[\widehat\mu(w)-c, \widehat\mu(w)+c\bigr].
$$
Here $c$ is the $\lceil(n'+1)(1-\alpha)\rceil$-th smallest of the $n'$ absolute residuals $\lvert Y_i'-\widehat\mu(W_i')\rvert$.

\item \emph{Conditional quantiles.} For $i=1,\ldots,n'$, the calibration score is $\max\bigl(\widehat q_{\frac{\alpha}{2}}(W_i')-Y_i', Y_i'-\widehat q_{1-\frac{\alpha}{2}}(W_i')\bigr)$. The prediction interval at $w$ is 
$$
\bigl[\widehat q_{\frac{\alpha}{2}}(w)-c, \widehat q_{1-\frac{\alpha}{2}}(w)+c\bigr].
$$
Here $c$ is the $\lceil(n'+1)(1-\alpha)\rceil$-th smallest of the $n'$ scores $\max\bigl(\widehat q_{\frac{\alpha}{2}}(W_i')-Y_i',\,Y_i'-\widehat q_{1-\frac{\alpha}{2}}(W_i')\bigr)$.

\end{itemize}
\end{enumerate}

\begin{algorithm}[H]
\caption{Conditional sampling, estimation, and inference.}\label{alg:conditional-sampling-estimation}
\begin{algorithmic}[1]
\Require Covariate $w$, fitted encoder $\widehat E$, fitted score $\widehat s$, grid $0=u_0<\cdots<u_J=T-T_0$, $m$ draws, levels $p\in(0,1),\alpha\in[\frac{1}{n'+1},1)$, and calibration data $(W_i',Y_i')_{i=1}^{n'}$.
\State Set $\widehat z=\widehat E(w)$ and $h_k=u_{k+1}-u_k$.
\For{$b=1,\ldots,m$}
    \State Draw $\widehat Y_{u_0}^{(b)}\sim\mathcal N(0,I_{d_Y})$.
    \For{$k=0,\ldots,J-1$}
        \State Draw $G_k^{(b)}\sim\mathcal N(0,I_{d_Y})$ and update
        $$\widehat Y_{u_{k+1}}^{(b)}=\widehat Y_{u_k}^{(b)}+h_k\bigl[\widehat Y_{u_k}^{(b)}+2\widehat s(T-u_k,\widehat Y_{u_k}^{(b)},\widehat z)\bigr]+\sqrt{2h_k} G_k^{(b)}.$$
    \EndFor
    \State Set $Y^{(b)}=\widehat Y_{u_J}^{(b)}$.
\EndFor
\State Compute $\widehat\mu_m(w)=\frac{1}{m}\sum_{b=1}^{m}Y^{(b)}$ and $\widehat F_m(y| w)=\frac{1}{m}\sum_{b=1}^{m}\mathbf 1_{\{Y^{(b)}\le y\}}$.
\State Evaluate $\widehat q_{v,m}(w)=\widehat F_m^{-1}(v| w)$ at $v\in\{p,\frac{\alpha}{2},1-\frac{\alpha}{2}\}$.
\State Form $\widehat C_{1-\alpha,m}(w)=[\widehat q_{\frac{\alpha}{2},m}(w),\widehat q_{1-\frac{\alpha}{2},m}(w)]$.
\State Repeat the sampling at each $W_i'$ to estimate the mean and the two endpoint quantiles.
\State For each score set below, let $c$ be its $\lceil(n'+1)(1-\alpha)\rceil$-th smallest score.
\State Use scores $|Y_i'-\widehat\mu_m(W_i')|$ and form $[\widehat\mu_m(w)-c,\widehat\mu_m(w)+c]$.
\State Use scores $\max\{\widehat q_{\frac{\alpha}{2},m}(W_i')-Y_i', Y_i'-\widehat q_{1-\frac{\alpha}{2},m}(W_i')\}$ and form
$$[\widehat q_{\frac{\alpha}{2},m}(w)-c, \widehat q_{1-\frac{\alpha}{2},m}(w)+c].$$
\Ensure Generated responses $\{Y^{(b)}\}_{b=1}^m$; 
conditional estimates $\widehat\mu_m(w)$, $\widehat F_m(\cdot|w)$, and $\widehat q_{p,m}(w)$; the basic quantile interval $\widehat C_{1-\alpha,m}(w)$, conformal prediction intervals $[\widehat\mu_m(w)-c,\widehat\mu_m(w)+c]$ and $[\widehat q_{\frac{\alpha}{2},m}(w)-c,\widehat q_{1-\frac{\alpha}{2},m}(w)+c]$.
\end{algorithmic}
\end{algorithm}

\section{Theory}\label{sec:theory}
In this section, we first bound the excess joint loss and squared encoding error in Theorem~\ref{thm:main-1}. We then track the effect of encoding error on the conditional response score and the generated law, obtaining the distributional bound in Lemma~\ref{thm:II-distribution}. Building on this analysis, Theorem~\ref{cor:est} establishes error bounds for conditional estimation and prediction, including Monte Carlo approximations, together with marginal coverage bounds for conformal intervals under the stated calibration conditions.

\subsection[Theoretical Guarantees for Diffusion Representation Learning]{Theoretical Guarantees for Diffusion Representation Learning}\label{sec:theory-stage1}
We use the representation learning objective with $0\le\lambda\le1$ and times $0<T_0<T<\infty$.
Write $\mathbb D_W$ for the $N$ unlabeled covariate observations and $\mathbb D_1$ for their augmentation with $m_1$ perturbations per observation. Let $\mathcal R_{I,\mathbb D_W}$ denote the risk over the covariate sample with $t,U$ integrated out.
For $r<d_W$, $E^*$ and the candidate encoders take values in $[-K,K]^r$ on the covariate support.
The ReLU networks in the covariate score class $\mathcal F_b$ use
\[\mathcal D_b=\mathcal{O}(\log N),~ \mathcal W_b=\mathcal{O}\bigl(N_I^{\frac{1+d_W+r}{2}}(\log N)^C\bigr),~ \mathcal S_b=\mathcal{O}\bigl(N_I^{\frac{1+d_W+r}{2}}(\log N)^C\bigr),~ \mathcal B_b=\exp\bigl(\mathcal{O}(\log^4 N)\bigr).\]
The ReLU networks in the encoder class $\mathcal E$ use
\[\mathcal D_E=\mathcal{O}(\log^4 N_I),~ \mathcal W_E=\mathcal{O}(N_I^{d_W}\log^7 N_I),~ \mathcal S_E=\mathcal{O}(N_I^{d_W}\log^9 N_I),~ \mathcal B_E=\exp\bigl(\mathcal{O}(\log^4 N_I)\bigr).\]
The score class clips state inputs at $C\sqrt{\log N}$ and bounds the output at the same order. We take $N_I\ge2$ to grow at most polynomially in $N$.

\begin{assumption}[Bounded Support]\label{ass:bounded-support}
The covariate $W_0$ has support $[-C,C]^{d_W}$ and a Lebesgue density bounded above and below by positive constants almost everywhere on its support.
\end{assumption}

Let $b_E^*$ be the score of $W_t$ conditional on $E(W_0)$, and write $b^*=b_{E^*}^*$. The squared encoding distance is
\[
d^2(E,E^*)=\inf_{O^\top O=I_r}\E\norm{E(W_0)-OE^*(W_0)}^2.
\]
The same matrix $O$ aligns the representations at all inputs.

\begin{assumption}[Encoder Identification]\label{ass:identification}
There is $c>0$ such that, for every $E\in\mathcal E$,
\[
c d^2(E,E^*)\le\mathcal L_I(b_E^*,E)-\mathcal L_I(b^*,E^*).
\]
\end{assumption}

\begin{assumption}[Conditional Score Stability]\label{ass:score-stability}
Uniformly over $E\in\mathcal E$, we have
\[
\E\norm{b_E^*(t,W_t,E(W_0))-b^*(t,W_t,E^*(W_0))}^2 \lesssim\mathcal L_I(b_E^*,E)-\mathcal L_I(b^*,E^*).
\]
\end{assumption}

\begin{assumption}[H\"older Continuity]\label{ass:encoder-holder}
For some $\beta_I>0$, each coordinate of $E^*$ is $\beta_I$-H\"older continuous on the covariate support. The class $\mathcal E$ contains a deterministic encoder that approximates $E^*$ on this support with uniform error $\mathcal{O}(N_I^{-\beta_I})$.
\end{assumption}

\begin{assumption}[Conditional Score Regularity]\label{ass:conditional-score-regularity}
The score $b^*$ extends to all $z\in[-K,K]^r$. It is Lipschitz in $z$ uniformly over $t\in[T_0,T]$ and $w\in\mathbb R^{d_W}$. On $[T_0,T]\times[-R,R]^{d_W}\times[-K,K]^r$, the extension is jointly $\beta_I$-H\"older, with a H\"older constant growing at most polynomially in $R$.
\end{assumption}

Under these conditions, we obtain the following theorem.

\begin{theorem}
\label{thm:main-1}
 Under Assumptions~\ref{ass:bounded-support}--\ref{ass:conditional-score-regularity}, let the four network parameters $\mathcal D_j$, $\mathcal W_j$, $\mathcal S_j$, and $\mathcal B_j$, for $j\in\{b,E\}$, satisfy the bounds specified above, and let $2\le N_I\le N^{c_0}$ for some $c_0>0$ independent of $N$. Then we have
\begin{equation}\label{eq:main}
\E\bigl(\mathcal L_I(\widehat b,\widehat E)-\mathcal L_I(b^*,E^*)\bigr) =\widetilde{\mathcal{O}} \Big(N_I^{-\beta_I}+\frac{N_I^{d_W}}{N}\Big).
\end{equation}
For $N_I\asymp N^{\frac{1}{d_W+\beta_I}}$, we obtain
\begin{equation}\label{eq:joint-rate}
\E\bigl(\mathcal L_I(\widehat b,\widehat E)-\mathcal L_I(b^*,E^*)\bigr) +\E d^2(\widehat E,E^*) =\widetilde{\mathcal{O}}(N^{-\frac{\beta_I}{d_W+\beta_I}}).
\end{equation}
\end{theorem}

\begin{remark}
The bounded support of $W_0$ and the Gaussian tails of the perturbation control the error from truncating the score network’s input $W_t$. We use H\"older regularity to bound the network approximation errors for the encoder and the conditional score. Lipschitz continuity in $z$ limits how much the score changes when the representation is perturbed. Whitening discourages representation collapse \cite{ermolov2021whitening}. Because the whitening penalty is invariant under orthogonal transformations, we measure encoder error by the distance $d$ after orthogonal alignment. Centering and covariance normalization constrain the first two moments of the representation. Assumption~\ref{ass:identification} further requires the excess population loss to control $d^2(E,E^*)$. Conditional score stability bounds the mean squared difference between the conditional scores in terms of the excess loss. Using this condition together with truncation, we obtain the variance bound needed for the Bernstein inequality applied to the sampling error \cite[Section~5]{vanerven2015}.

The two terms in \eqref{eq:main} correspond to approximation error and sampling error. By Lemma~\ref{lem:approximation-stage-1Error} and Appendix~\ref{app:approximation-proof}, we obtain an encoder approximation with uniform error $\mathcal{O}(N_I^{-\beta_I})$ and a score approximation with mean squared error $\mathcal{O}(N_I^{-\beta_I})$. Their parameter counts are $\mathcal{O}(N_I^{d_W}\log N_I)$ and $\widetilde{\mathcal{O}}(N_I^{\frac{1+d_W+r}{2}})$, respectively, within the stated network bounds since $r<d_W$. By balancing $N_I^{-\beta_I}$ and $N_I^{d_W}/N$, we obtain the choice $N_I\asymp N^{\frac{1}{d_W+\beta_I}}$. Under identification, we obtain the same rate for the expected squared encoder error after orthogonal alignment. When $\mathcal P(E^*)=0$, the comparison encoder's whitening penalty is $\mathcal{O}(N_I^{-2\beta_I})$.
\end{remark}

\subsection[Theoretical Guarantees for Downstream Estimation and Inference]{Theoretical Guarantees for Downstream Estimation and Inference}\label{sec:theory-stage2}
We next study how the learned representation affects the conditional response model, using the sampling scheme and denoising risks from Section~\ref{sec:stage2}.
Write $p_t(\cdot| z)$ for the OU density and $s^*$ for its score. For conditional response modeling, the diffusion times are $T_0=2N_{II}^{-\frac{2\beta_{II}}{\beta_{II}\wedge1}}$ and $T=2\beta_{II}\log N_{II}-T_0$.
For the ReLU response score class $\mathcal S$, we use the bounds in \cite[Lemma~4.2]{chen2026}.
\[
\mathcal D_s=\mathcal{O}(\log^4N_{II}),~ \mathcal W_s=\mathcal{O}(N_{II}^{d_Y+r}\log^7N_{II}),~ \mathcal S_s=\mathcal{O}(N_{II}^{d_Y+r}\log^9N_{II}),~ \mathcal B_s=\exp\bigl(\mathcal{O}(\log^4N_{II})\bigr).
\]
Each score network satisfies \mbox{$\sup_{t,y,z}\lVert \sigma_t s(t,y,z)\rVert_\infty \lesssim \sqrt{\log N_{II}}$}. The networks clip the state input at $C\sqrt{\log N_{II}}$. To align the learned and target representations, the score class allows an orthogonal transformation of $z$ before clipping it to $[-K,K]^r$.
Under response sufficiency, the conditional law of $Y$ given $W$ depends on $W$ only through $E^*(W)$. We use the regularity of the conditional density to bound the change in the response score when $E^*(W)$ is replaced by the aligned learned representation.

\begin{assumption}[Response Sufficiency and Conditional Density Regularity]
\label{ass:II-response}
Suppose $Y\perp W| E^*(W)$, with $Y\in[0,1]^{d_Y}$ and $E^*(W)\in[-K,K]^r$ almost surely. The conditional density $p_0$ satisfies the following conditions.
\begin{enumerate}
\item For every $z\in[-K,K]^r$, $p_0(\cdot| z)$ is a density on $[0,1]^{d_Y}$. The density is bounded above and away from zero on $[0,1]^{d_Y}\times[-K,K]^r$.
\item The density $p_0$ is jointly $\beta_{II}$-H\"older on $[0,1]^{d_Y}\times[-K,K]^r$ for some $\beta_{II}>0$.
\item For some $a\in(0,\frac{1}{2})$, the restriction of $p_0$ to $([0,1]^{d_Y}\setminus[a,1-a]^{d_Y})\times[-K,K]^r$ extends to a $(3\beta_{II}+2)$-H\"older function on $[-1,1]^{d_Y}\times[-K,K]^r$.
\item All partial derivatives of $p_0$ with respect to $z$ of order at most $\lfloor6\beta_{II}+3\rfloor+1$ are uniformly bounded on $[0,1]^{d_Y}\times[-K,K]^r$.
\end{enumerate}
\end{assumption}

Combining Theorem~\ref{thm:main-1} with Lemmas~\ref{thm:II-main} and \ref{lem:II-tv}, we obtain the following bound on squared total variation for the generated conditional law, with separate contributions from representation error and the labeled sample.

\begin{lemma}[Conditional Distribution Error]\label{thm:II-distribution}
Suppose that Theorem~\ref{thm:main-1} and Lemma~\ref{thm:II-main} apply. Take
$N_{II}\asymp n^{\frac{1}{2\beta_{II}+d_Y+r}},~~m_2\asymp \frac{N_{II}^{2\beta_{II}}}{T_0}.$ Let the maximum step $h$ satisfy
$h\log N_{II}\exp(C\log^8 N_{II})\lesssim N_{II}^{-2\beta_{II}}$,
where $C=\mathcal{O}(1)$ is chosen to satisfy the uniform squared Lipschitz bound in the proof of Lemma~\ref{lem:II-tv}. Then the generated conditional law satisfies
\begin{equation}\label{eq:law-rate}
\E \TV^2\bigl(\widehat P(\cdot| W),P(\cdot| W)\bigr) \lesssim \widetilde{\mathcal{O}} \left(N^{-\frac{\beta_I}{d_W+\beta_I}} +n^{-\frac{2\beta_{II}}{2\beta_{II}+d_Y+r}}\right).
\end{equation}
If $N\gtrsim n^{\frac{2\beta_{II}(d_W+\beta_I)} {\beta_I(2\beta_{II}+d_Y+r)}}$, we obtain
$$\E \TV^2\bigl(\widehat P(\cdot| W),P(\cdot| W)\bigr) \lesssim \widetilde{\mathcal{O}}\left(n^{-\frac{2\beta_{II}}{2\beta_{II}+d_Y+r}}\right).$$
\end{lemma}

\begin{remark}
By comparing reverse path laws, we obtain a bound for the generated law in terms of the integrated score error \citep{chen2023sampling}.
The lower endpoint $T_0$ controls early stopping, and the upper endpoint $T$ controls Gaussian initialization. The condition on $h$ accounts for the growth of the score network's Lipschitz constant. These choices keep all three sampling errors within the response estimation rate. In \eqref{eq:law-rate}, the labeled sample term depends on the representation dimension $r$ through $d_Y+r$, while the original conditioning dimension is $d_W$. Under response sufficiency, $E^*(W)$ preserves the conditional response law in fewer conditioning coordinates. Learning that representation contributes the separate term $N^{-\frac{\beta_I}{d_W+\beta_I}}$. When $N$ satisfies the condition in Lemma~\ref{thm:II-distribution}, this contribution is no larger than the labeled sample term, up to logarithmic factors.
\end{remark}

The following theorem bounds the errors of the conditional mean and, for scalar responses, the CDF, quantiles at fixed levels, and central prediction intervals, including their Monte Carlo estimates. Under the stated calibration conditions, it also establishes marginal coverage bounds for split-conformal intervals at finite sample sizes.

\begin{theorem}
\label{cor:est}
In parts (1)--(4), assume the conditions of the final assertion of Lemma~\ref{thm:II-distribution} and take $m\gtrsim n^{\frac{2\beta_{II}}{2\beta_{II}+1+r}}$. In parts (2)--(5), let $d_Y=1$.

\begin{enumerate}

\item Suppose there exists a constant $C>0$ such that $\int\norm{y}^2 \widehat P(\mathrm dy| w)\le C$ almost surely for $P_W$-almost every $w$. Then we have
\[
\E\norm{\widehat\mu(W)-\mu(W)}^2,~ \E\norm{\widehat\mu_m(W)-\mu(W)}^2\le\widetilde{\mathcal{O}}\bigl(n^{-\frac{2\beta_{II}}{2\beta_{II}+d_Y+r}}\bigr).
\]

\item The conditional CDF estimators satisfy
\[
\E\sup_{y\in\mathbb R}\bigl|\widehat F(y| W)-F(y| W)\bigr|^2,~ \E\sup_{y\in\mathbb R}\bigl|\widehat F_m(y| W)-F(y| W)\bigr|^2\le\widetilde{\mathcal{O}}\bigl(n^{-\frac{2\beta_{II}}{2\beta_{II}+1+r}}\bigr).
\]

\item Fix $0<p<1$. Under the moment bound in part (1), we have
\[\E\bigl|\widehat q_p(W)-q_p(W)\bigr|^2,\quad \E\bigl|\widehat q_{p,m}(W)-q_p(W)\bigr|^2\le\widetilde{\mathcal{O}}\bigl(n^{-\frac{2\beta_{II}}{2\beta_{II}+1+r}}\bigr).\]

\item For $0<\alpha<1$, the fitted central prediction interval and its Monte Carlo approximation satisfy
\[
\E\bigl|P(\widehat C_{1-\alpha}(W)| W)-(1-\alpha)\bigr|^2,~ \E\bigl|P(\widehat C_{1-\alpha,m}(W)| W)-(1-\alpha)\bigr|^2\le\widetilde{\mathcal{O}}\bigl(n^{-\frac{2\beta_{II}}{2\beta_{II}+1+r}}\bigr).
\]
Here, $P(\widehat C| W)$ is the true conditional mass of the realized interval. 

\item If the calibration and test pairs are exchangeable and independent of training, with almost surely distinct scores for each method, then for $\frac{1}{n'+1}\le\alpha<1$, we have
\[
\begin{aligned}
1-\alpha &\le P\bigl(Y\in[\widehat\mu(W)-c,\,\widehat\mu(W)+c]\bigr)<1-\alpha+\frac{1}{n'+1},\\
1-\alpha &\le P\bigl(Y\in[\widehat q_{\frac{\alpha}{2}}(W)-c,\,\widehat q_{1-\frac{\alpha}{2}}(W)+c]\bigr)<1-\alpha+\frac{1}{n'+1}.
\end{aligned}
\]
\end{enumerate}

\end{theorem}

\begin{remark}
If we use the first assertion of Lemma~\ref{thm:II-distribution} and retain the other conditions of the respective parts of Theorem~\ref{cor:est}, we obtain the two-term rate in \eqref{eq:law-rate} for parts (1)--(4). The Monte Carlo estimates add an error of order $\mathcal{O}(m^{-1})$.
Under the conditions of part (4) and the moment bound in part (1) of Theorem~\ref{cor:est}, the same rate as in part (4) holds for the expected squared maximum endpoint error of each central prediction interval.

For scalar $Y$, when $N$ satisfies the condition in the final assertion of Lemma~\ref{thm:II-distribution}, we obtain the rate $\widetilde{\mathcal{O}}(n^{-\frac{2\beta_{II}}{2\beta_{II}+r+1}})$ for the fitted mean under the moment condition in Theorem~\ref{cor:est}. The fitted law also provides the CDF, quantiles, and central prediction interval at the rate stated in that theorem. Taking $m\gtrsim n^{\frac{2\beta_{II}}{2\beta_{II}+r+1}}$ keeps the additional Monte Carlo error within this rate.
The dimension $r+1$ reflects estimation of the conditional density in both the scalar response and the representation. For direct regression on an $r$-dimensional manifold, when the graph approximation error is small compared with the main error term, \citet[Theorem~1]{moscovich2017minimax} establish the pointwise rate $n^{-\frac{2}{2+r}}$ for Lipschitz regression, and the expected integrated rate for Euclidean responses with $0<\beta_{II}\le1$ is $n^{-\frac{2\beta_{II}}{2\beta_{II}+r}}$ \cite[Theorem~3.2]{qiu2024semi}. For semi-supervised Sobolev regression with integer $s\ge2$, the expected integrated squared error is $\mathcal{O}(n^{-\frac{2s}{d+4s}}\log^4 n)$ when the unlabeled sample term is small compared with the main error term \cite[Theorem~3]{ding2025sobolev}. At $s=\beta_{II}$ and $d=d_W$, the polynomial exponent of the bound for the fitted mean is larger when $r+1<d_W+2\beta_{II}$. For correctly specified kernel regression with $\lambda_j\asymp j^{-q}$, $q>2$, \citet[Corollary~3.5]{kimkim2026} obtain the integrated squared error bound $\mathcal{O}_{\mathbb P}(n^{-\frac{q}{q+1}})$ when the operator, input perturbation, and ridge errors can be ignored.

In part (5) of Theorem~\ref{cor:est}, each method has its own calibration threshold $c$. The same coverage bounds apply to the Monte Carlo versions when we use the same calibration rule and independent draws for each pair, provided the calibration and test scores are almost surely distinct. The lower coverage bound remains valid without distinctness.
\end{remark}

\section{Proof Sketches}\label{sec:proof-sketches}
The proofs of the results in Section~\ref{sec:theory} separate sampling and approximation errors before transferring the resulting score bounds to the generated law and downstream quantities.

\subsection{Analysis of Diffusion Representation Learning}\label{sec:stage1-sketch}
By projecting onto functions of $t,W_t,E(W_0)$, we obtain the population identity below. We insert $\mathcal R_{I,\mathbb D_W}$ at the fitted networks to separate the error due to sampling covariates from the error due to sampling perturbations. At a deterministic comparison pair, the empirical risk is unbiased, and a Taylor expansion bounds the whitening bias by $\mathcal{O}(N^{-1})$.

\begin{lemma}[Error Decomposition]\label{lem:decomposition-1}
By conditional projection at $E$, we have
\begin{align*}
\mathcal L_I(b,E)-\mathcal L_I(b^*,E^*) &=\E\left\|b(t,W_t,E(W_0))-b_E^*(t,W_t,E(W_0))\right\|_2^2\\
&\quad+\mathcal L_I(b_E^*,E)-\mathcal L_I(b^*,E^*).
\end{align*}
For any $(b,E)\in\mathcal F_b\times\mathcal E$, we have
\begin{equation}\label{eq:decomp}
\begin{aligned}
\E\bigl(\mathcal L_I(\widehat b,\widehat E)-\mathcal L_I(b^*,E^*)\bigr) \le &\mathcal L_I(b,E)-\mathcal L_I(b^*,E^*)+\E(\mathcal R_I-\mathcal R_{I,\mathbb D_W})(\widehat b,\widehat E)\\
&+\E(\mathcal R_{I,\mathbb D_W}-\widehat{\mathcal R}_I)(\widehat b,\widehat E)+\lambda\E\bigl(\mathcal P(\widehat E)-\widehat{\mathcal P}(\widehat E)\bigr) +\mathcal{O}(N^{-1}).
\end{aligned}
\end{equation}
\end{lemma}
For the two sampling terms in \eqref{eq:decomp}, we average the truncated loss contrast over the perturbations of each observation. By conditional projection and score stability, we obtain
\[
\E\norm{b(t,W_t,E(W_0))-b^*(t,W_t,E^*(W_0))}^2 \lesssim \mathcal L_I(b,E)-\mathcal L_I(b^*,E^*).
\]
The variance of each block is at most $C\log N$ times the excess loss. We apply Bernstein's inequality on a cover of the joint score and encoder class, then account for the truncated Gaussian tails.

\begin{lemma}[Statistical Error in Representation Learning]\label{lem:statistical-stage-1}
Under Assumptions~\ref{ass:bounded-support}--\ref{ass:score-stability} and the network bounds in Section~\ref{sec:theory-stage1}, the two sampling terms in \eqref{eq:decomp} satisfy
\begin{equation}\label{eq:sample}
\begin{aligned}
\E(\mathcal R_I-\mathcal R_{I,\mathbb D_W})(\widehat b,\widehat E) +\E(\mathcal R_{I,\mathbb D_W}-\widehat{\mathcal R}_I)(\widehat b,\widehat E)\le \frac{1}{4}\E\bigl(\mathcal L_I(\widehat b,\widehat E)-\mathcal L_I(b^*,E^*)\bigr) +\widetilde{\mathcal{O}} \left(\frac{N_I^{d_W}}{N}\right).
\end{aligned}
\end{equation}
\end{lemma}

The Lipschitz bound with respect to $z$ controls the risk change caused by a uniform encoder error of $\mathcal{O}(N_I^{-\beta_I})$. On the clipped box, we approximate $b^*$ uniformly by a ReLU network with error $\mathcal{O}(N_I^{-\frac{\beta_I}{2}})$. By conditional projection, we bound the contribution of this score approximation to the risk by its squared approximation error.

\begin{lemma}[Approximation Error in Representation Learning]\label{lem:approximation-stage-1}
Under the preceding assumptions, there is a deterministic comparison pair $(b,E)\in\mathcal F_b\times\mathcal E$ such that
\begin{equation}\label{eq:approx}
\mathcal L_I(b,E)-\mathcal L_I(b^*,E^*)\lesssim \widetilde{\mathcal{O}}(N_I^{-\beta_I}).
\end{equation}
\end{lemma}

For the whitening term in \eqref{eq:decomp}, we expand the penalty in the empirical moments of the representation. Using concentration on an encoder cover, we bound the expected quadratic remainder by $\widetilde{\mathcal{O}}(\frac{N_I^{d_W}}{N})$. After subtracting the mean-zero linear term at the aligned $E^*$, we obtain a variance bound of $Cd^2(E,E^*)$, which is controlled by the excess loss.

\begin{lemma}[Whitening Error]\label{lem:whitening}
Under Assumptions~\ref{ass:bounded-support} and \ref{ass:identification}, we have
\begin{equation}\label{eq:whitening}
\lambda\E\bigl(\mathcal P(\widehat E)-\widehat{\mathcal P}(\widehat E)\bigr) \le\frac{1}{4}\E\bigl(\mathcal L_I(\widehat b,\widehat E)-\mathcal L_I(b^*,E^*)\bigr) +\widetilde{\mathcal{O}} \left(\frac{N_I^{d_W}}{N}\right).
\end{equation}
\end{lemma}

Substituting \eqref{eq:sample}, \eqref{eq:approx}, and \eqref{eq:whitening} into \eqref{eq:decomp} and absorbing the two excess loss terms into the left-hand side, we obtain \eqref{eq:main}. By identification and the stated choice of $N_I$, we obtain \eqref{eq:joint-rate}. The proofs are in Appendix~\ref{sec:error-1}.

\subsection{Analysis of Downstream Estimation and Inference}\label{sec:stage2-sketch}

Conditional on $\mathbb D_1$, the learned encoder is fixed. By response sufficiency, we identify $s^*(t,Y_t,E^*(W))$ as the projection given $t,Y_t,W$. We insert $\mathcal R_{II,\mathbb D_Y}$ and $\widehat{\mathcal R}_{II}$ at the fitted and comparison scores. By empirical optimality, we separate the error due to sampling labeled observations from the error due to sampling perturbations.

\begin{lemma}[Response Score Error Decomposition]\label{lem:II-decomp}
For a $\mathbb D_1$-measurable $s\in\mathcal S$, we obtain by empirical optimality
\begin{equation}\label{eq:II-decomp}
\begin{aligned}
\mathcal{R}_{II}(\widehat s,\widehat E)-\mathcal{R}_{II}(s^*,E^*)&\le \mathcal{R}_{II}(s,\widehat E)-\mathcal{R}_{II}(s^*,E^*)\\
&~~ +(\mathcal{R}_{II}-\mathcal{R}_{II,\mathbb D_Y})(\widehat s,\widehat E) -(\mathcal{R}_{II}-\mathcal{R}_{II,\mathbb D_Y})(s,\widehat E)\\
&~~ +(\mathcal{R}_{II,\mathbb D_Y}-\widehat{\mathcal{R}}_{II})(\widehat s,\widehat E) -(\mathcal{R}_{II,\mathbb D_Y}-\widehat{\mathcal{R}}_{II})(s,\widehat E).
\end{aligned}
\end{equation}
By response sufficiency, we have
\[
(T-T_0)\bigl(\mathcal{R}_{II}(s,\widehat E)-\mathcal{R}_{II}(s^*,E^*)\bigr) =\int_{T_0}^T\E \left[\norm{s(t,Y_t,\widehat E(W))-s^*(t,Y_t,E^*(W))}^2|\mathbb D_1\right] dt .
\]
For $\widehat s$, we condition on both samples.
\end{lemma}

For the labeled sample contrast in \eqref{eq:II-decomp}, we average over diffusion time and noise. The variance is bounded by the squared score difference up to logarithmic factors, so we apply Bernstein's inequality on a score network cover. In the perturbation contrast, the common term $\frac{\|U\|^2}{\sigma_t^2}$ cancels. We then use conditional symmetrization over $nm_2$ draws and a second-moment bound of order $T_0^{-1}$ up to logarithmic factors.

\begin{lemma}[Statistical Error in Response Score Estimation]\label{lem:II-stat}
Under Assumption~\ref{ass:II-response} and the network bounds in Section~\ref{sec:theory-stage2}, the labeled sample contrast for every $\mathbb D_1$-measurable $s\in\mathcal S$ satisfies
\begin{equation}\label{eq:II-sample}
\begin{aligned}
&\E\Bigl((\mathcal{R}_{II}-\mathcal{R}_{II,\mathbb D_Y})(\widehat s,\widehat E) -(\mathcal{R}_{II}-\mathcal{R}_{II,\mathbb D_Y})(s,\widehat E)\Bigr)\\
&~~\le \frac{1}{4}\E\norm{\widehat s(t,Y_t,\widehat E(W)) -s(t,Y_t,\widehat E(W))}^2 +\widetilde{\mathcal{O}}(\frac{N_{II}^{d_Y+r}}{n}).
\end{aligned}
\end{equation}
With $G_{s,E}(t,U;w,y)=\norm{s(t,m_ty+\sigma_tU,E(w))}^2 +\frac{2\langle s(t,m_ty+\sigma_tU,E(w)),U\rangle}{\sigma_t}$, the perturbation term satisfies
\begin{equation}\label{eq:II-noise}
\begin{aligned}
\E\sup_{s\in\mathcal S}\left| \frac{1}{n}\sum_i\E_{t,U}G_{s,\widehat E}(t,U;W_i,Y_i) -\frac{1}{nm_2}\sum_{i,j}G_{s,\widehat E}(t_{ij},U_{ij};W_i,Y_i) \right|\le \widetilde{\mathcal{O}} \left( \sqrt{\frac{N_{II}^{d_Y+r}}{nm_2T_0}}\right).
\end{aligned}
\end{equation}
\end{lemma}

For the comparison term in \eqref{eq:II-decomp}, we align $\widehat E$ with $E^*$ by an orthogonal transformation and clip the output to $[-K,K]^r$.
A uniform density ratio bound transfers the network approximation to the true law.
Using the density lower bound and the Lipschitz bound with respect to $z$, we obtain
\[
\KL\bigl(p_0(\cdot| z) \| p_0(\cdot| z')\bigr) \lesssim \norm{z-z'}^2.
\]
Let $O$ be the aligning matrix. Taking $z=E^*(W)$ and $z'=\clip(O^\top\widehat E(W),-K,K)$ and averaging over $W$, we bound the relative entropy contribution by the squared encoding error. The decrease in relative entropy along the forward diffusion then controls the integrated squared score difference.

\begin{lemma}[Conditional Score Approximation]\label{lem:II-approx}
Under Assumption~\ref{ass:II-response}, there is a comparison score $s\in\mathcal S$, measurable with respect to $\mathbb D_1$, such that
\begin{equation}\label{eq:II-approx-rate}
\E\int_{T_0}^T\norm{s(t,Y_t,\widehat E(W))-s^*(t,Y_t,E^*(W))}^2 dt\lesssim \E d^2(\widehat E,E^*)+N_{II}^{-2\beta_{II}}\log^2 N_{II}.
\end{equation}
\end{lemma}

Splitting at $s^*$, we bound the quarter term in \eqref{eq:II-sample} by half the fitted excess risk plus half the comparison excess risk. After absorbing the fitted term and multiplying by $T-T_0$, we obtain the following integrated score bound from \eqref{eq:II-approx-rate} and the stated choices of $N_{II},m_2$, which keep both sampling terms at order $\widetilde{\mathcal{O}}(N_{II}^{-2\beta_{II}})$.

\begin{lemma}[Conditional Score Estimation Error]\label{thm:II-main}
Under Assumption~\ref{ass:II-response} and the conditional response sampling conditions and the network constraints on $\mathcal S$ specified in Section~\ref{sec:theory-stage2}, take
$N_{II}\asymp n^{\frac{1}{2\beta_{II}+d_Y+r}},  m_2\asymp\frac{N_{II}^{2\beta_{II}}}{T_0}.$
Then we have
\begin{equation}\label{eq:II-main}
\begin{aligned}
\E\int_{T_0}^T\norm{\widehat s(t,Y_t,\widehat E(W))-s^*(t,Y_t,E^*(W))}^2 dt\lesssim \E d^2(\widehat E,E^*)+ \widetilde{\mathcal{O}} \left(n^{-\frac{2\beta_{II}}{2\beta_{II}+d_Y+r}}\right).
\end{aligned}
\end{equation}
\end{lemma}

\begin{remark}
Sufficiency means $E^*(W)$ retains the entire conditional law of $Y$ \citep{huang2024deep}. The extra smoothness near the response boundary is used to approximate the score there \cite[Assumption~2.6]{oko2023diffusion}. The density lower bound and smoothness with respect to $z$ control the relative entropy between conditional laws. This explains why the first term in \eqref{eq:II-main} is proportional to the squared encoding error.
The second term depends on $d_Y+r$, the joint dimension of the response and representation \citep{tang2025conditional}. The proof separates the error from $n$ labeled observations and the Monte Carlo error from $nm_2$ perturbations. The choice of $m_2$ keeps the perturbation error within the labeled sample rate. Once the encoding error is of that order or smaller, the labeled sample determines the rate.
\end{remark}

We compare the exact and discretized reverse paths with the same initial law $p_T(\cdot| E^*(w))$. By Girsanov's theorem, we bound the KL divergence between their path laws by the integrated squared drift difference. We split this difference at the fitted drift evaluated at the current time and state. Using Lipschitz continuity and mean squared increments of order $\mathcal{O}(u-u_k)$, we bound the EM error. The EM kernel contracts the error from Gaussian initialization, and H\"older regularity controls the density change caused by stopping at $T_0$.

\begin{lemma}[Conditional Distribution Error Decomposition]\label{lem:II-tv}
Under Assumption~\ref{ass:II-response}, the fitted EM samplers with endpoint laws $\widehat P(\cdot| w)$ and $\widetilde P(\cdot| w)$ use standard Gaussian and $p_T(\cdot| E^*(w))$ initialization, respectively. The maximum step is $h\le1$. For each sampler, initialization, Gaussian increments, and training data are mutually independent. For $P_W$-almost every $w$, we have
\begin{equation}\label{eq:II-tv-decomp}
\begin{aligned}
\TV^2\bigl(\widehat P(\cdot| w),P(\cdot| w)\bigr) \lesssim &\TV^2\bigl(\widehat P(\cdot| w),\widetilde P(\cdot| w)\bigr)+\TV^2\bigl(\widetilde P(\cdot| w),p_{T_0}(\cdot| E^*(w))\bigr)\\
&~~ +\TV^2\bigl(p_{T_0}(\cdot| E^*(w)),P(\cdot| w)\bigr).
\end{aligned}
\end{equation}
Combining the three bounds, we obtain
\begin{align*}
\E \TV^2\bigl(\widehat P(\cdot| W),P(\cdot| W)\bigr)&\lesssim e^{-2T}+T_0^{\beta_{II}\wedge1} +h(T-T_0)\exp(C\log^8 N_{II})\\
&~~~~+\E\int_{T_0}^T \norm{\widehat s(t,Y_t,\widehat E(W))-s^*(t,Y_t,E^*(W))}^2 dt .
\end{align*}
\end{lemma}
For the chosen times and step size, the sampler errors are of order $\mathcal{O}(N_{II}^{-2\beta_{II}})$. Combining Lemma~\ref{lem:II-tv} with \eqref{eq:II-main} and \eqref{eq:joint-rate}, we obtain \eqref{eq:law-rate}.

For the mean bound in Theorem~\ref{cor:est}, we use the endpoint KL bound and the moment condition to control the error relative to the law at $T_0$, with an $\mathcal{O}(T_0)$ early-stopping bias. TV controls the CDF error and hence the conditional mass of the central interval. The density lower bound and the fitted second moment transfer the CDF bound to quantile error. For Monte Carlo quantiles, we omit each generated draw in turn to separate the CDF error from the squared magnitude of that draw.
For the conformal intervals, we use exchangeability and almost sure distinctness of the calibration and test scores to obtain both marginal coverage bounds from the uniform rank of the test score.
The proofs are in Appendix~\ref{app:stage2-proofs}.

\section{Numerical Experiments}\label{sec:numerical}

We use simulated and real data to examine two questions: how the learned representation affects point prediction, and how closely prediction interval coverage matches the nominal level. We first consider three regression models with different conditional means and noise distributions, followed by YearPredictionMSD and Protein Structure. In these representation comparisons, we compare Ours with PCA-CD \citep{pearson1901lines,jolliffe2002pca}, AE-CD \citep{hinton2006reducing}, and DRL-CD \citep{mittal2023diffusion} in terms of point prediction error and prediction interval coverage. We also compare Ours with virtual adversarial training (VAT) \citep{miyato2019vat} and Mean Teacher \citep{tarvainen2017mean} on Superconductivity and Protein Structure. This additional comparison evaluates point prediction against methods that also use unlabeled data.

Each baseline first maps the covariates to a representation and then fits a conditional diffusion response estimator, denoted by the suffix CD. PCA-CD projects the covariates onto their leading $r$ principal components. AE-CD learns a nonlinear representation by jointly training an encoder and decoder to minimize covariate reconstruction error. DRL-CD adapts the static deterministic diffusion representation method of \citet{mittal2023diffusion} to tabular data, using a representation conditioned denoising score matching objective. Using the same family of conditional response models for all four methods allows us to compare the representations within a common response modeling framework.

\subsection{Simulation Studies}\label{subsec:simulation}

We consider three regression models in which a low dimensional signal is embedded in 32 observed covariates. Let $r_0$ denote the number of signal coordinates used to generate the data, and let $A\in\mathbb R^{32\times r_0}$ be a dense matrix satisfying $A^\top A=I_{r_0}$, where $I_d$ denotes the $d\times d$ identity matrix. We generate the observed covariate $W$ and signal coordinates $S$ from a standard Gaussian vector $G$ by
$$G\sim\mathcal N(0,I_{32}),~~W=(I_{32}+AA^\top)G,~~S=\frac12A^\top W.$$
By this construction, we obtain $W\sim\mathcal N(0,I_{32}+3AA^\top)$ and $S\sim\mathcal N(0,I_{r_0})$. We set $r_0=3$ for Models (I) and (II) and $r_0=5$ for Model (III). The true signal map is $z_0(W)=\Phi(S)$ in Model (I), where the standard normal distribution function $\Phi$ acts coordinatewise, and $z_0(W)=S$ in Models (II) and (III). The signal coordinates determine the response, but all methods are fitted using only the full observed covariate $W$.
For model $s\in\{\mathrm I,\mathrm{II},\mathrm{III}\}$, the response is generated as
$$Y=f_s\{z_0(W)\}+a_s\{z_0(W)\}\xi_s,~~\xi_s\perp W.$$
Here $f_s$ is the conditional mean function, $a_s$ is the noise scale function, and $\xi_s$ is independent noise. Table~\ref{tab:simulation-settings} specifies the three models, with $z_j$ denoting the $j$th coordinate of the signal vector $z$. Models (I) and (III) follow the regression mechanisms in \citet{jiao2025model}. Model (I) uses Gaussian noise with constant variance, whereas Model (III) uses Gaussian noise whose scale depends on the covariates. Model (II) combines a sine term and an interaction term in its conditional mean with heteroscedastic Laplace noise. The Laplace noise has unit scale, density $e^{-|x|}/2$, and variance $2$. The conditional variances are therefore $1$, $2a_{\mathrm{II}}\{z_0(W)\}^2\in(0.18,0.50)$, and $a_{\mathrm{III}}\{z_0(W)\}^2$ in Models (I), (II), and (III), respectively.

\begin{table}[!htb]
\centering
\small
\setlength{\tabcolsep}{3pt}
\renewcommand{\arraystretch}{1.25}
\caption{Simulation settings.}
\label{tab:simulation-settings}
\begin{tabular}{lcclcl}
\toprule
Model & $r_0$ & $r$ & $f_s(z)$ & $a_s(z)$ & $\xi_s$ \\
\midrule
(I) & $3$ & $3,6$ & $(z_1-1)^2+(z_2+1)^3-3z_3$ & $1$ & $\mathcal N(0,1)$ \\
(II) & $3$ & $3,6$ & $2\sin(z_1)+\frac12z_2z_3$ & $0.3+0.2\Phi(z_3)$ & $\mathrm{Laplace}(0,1)$ \\
(III) & $5$ & $5,10$ & $z_1^2+\frac12\exp(z_2+z_3/3)+z_4-z_5$ & $(1+z_2^2+z_5^2)/8$ & $\mathcal N(0,1)$ \\
\bottomrule
\end{tabular}
\end{table}

Each model contains 20,000 observations, divided into 16,000 for representation learning, 3,200 for labeled response fitting, 400 for validation, 200 for testing, and 200 for calibration. The nominal five subset allocation is $80:16:2:1:1$. We first learn the representation from covariates alone, then hold it fixed while fitting the response model. Covariate standardization uses only the representation training subset, and response standardization uses only the labeled training responses. Validation, test, and calibration observations are excluded from training.

The neural representation models are trained for 20,000 gradient updates, while PCA-CD fits a principal component map. All conditional response models are trained for 2,000 epochs, with validation performed every ten epochs. We use $r\in\{3,6\}$ for Models (I) and (II) and $r\in\{5,10\}$ for Model (III). For each model--dimension setting, the tables report average results over three random seeds. The real data comparisons below use the same training and evaluation procedure, with dataset specific dimensions and training budgets.

For each input, we generate $m=100$ conditional responses and average them to obtain the point prediction $\widehat\mu_m$. We measure prediction error on the original response scale by
$$\operatorname{RMSE}=\left\{\frac{1}{n_{\mathrm{test}}}\sum_{i=1}^{n_{\mathrm{test}}}\bigl(Y_i-\widehat\mu_m(W_i)\bigr)^2\right\}^{1/2}.$$
Here $n_{\mathrm{test}}$ denotes the test sample size. The lowest mean RMSE in each setting is shown in bold.

We examine three nominal $95\%$ prediction intervals: basic quantile intervals (BQ), conformal mean intervals (CM), and conformal quantile intervals (CQ). The BQ endpoints are $L(w)=\widehat q_{0.025,m}(w)$ and $U(w)=\widehat q_{0.975,m}(w)$, calculated by the empirical generalized inverse in \eqref{eq:conditional-quantile-mc}. CM calibrates intervals centered at $\widehat\mu_m(w)$ using absolute residuals \citep{lei2018distributionfree}, while CQ calibrates the BQ endpoints \citep{romano2019conformalized}. For a calibration pair $(W_j^{\mathrm{cal}},Y_j^{\mathrm{cal}})$, the corresponding scores are $R_j^{\mathrm{CM}}=|Y_j^{\mathrm{cal}}-\widehat\mu_m(W_j^{\mathrm{cal}})|$ and $R_j^{\mathrm{CQ}}=\max\{L(W_j^{\mathrm{cal}})-Y_j^{\mathrm{cal}},Y_j^{\mathrm{cal}}-U(W_j^{\mathrm{cal}})\}$. For each score type, we take its $\lceil0.95(n_{\mathrm{cal}}+1)\rceil$th order statistic as the calibration correction $c$, where $n_{\mathrm{cal}}$ denotes the calibration sample size. The CM and CQ intervals are $[\widehat\mu_m(w)-c_{\mathrm{CM}},\widehat\mu_m(w)+c_{\mathrm{CM}}]$ and $[L(w)-c_{\mathrm{CQ}},U(w)+c_{\mathrm{CQ}}]$, respectively. The CQ scores and correction retain their signs, so calibration can either expand or contract the BQ interval.

For $k\in\{\mathrm{BQ},\mathrm{CM},\mathrm{CQ}\}$, we report the prediction interval coverage probability as
$$\operatorname{PICP}_{95,k}=\frac{100}{n_{\mathrm{test}}}\sum_{i=1}^{n_{\mathrm{test}}}\mathbf 1_{\{Y_i\in I_k(W_i)\}},$$
where $I_k$ is the corresponding interval and its endpoints are included when counting coverage. The columns PICP95-BQ, PICP95-CM, and PICP95-CQ report mean test coverage in percent. Coverage is assessed by its closeness to the nominal $95\%$ level. RMSE measures point prediction error, whereas coverage measures how often the interval contains the observed response.

\begin{table}[!htb]
\centering
\small
\setlength{\tabcolsep}{2pt}
\caption{Results for Model (I).}
\label{tab:simulation-I}
\begin{tabular}{lrrrrrrrr}
\toprule
& \multicolumn{4}{c}{Model (I)--$r=3$} & \multicolumn{4}{c}{Model (I)--$r=6$} \\
\cmidrule(lr){2-5}\cmidrule(lr){6-9}
Method & RMSE & \shortstack{PICP$_{95}$-BQ\\(\%)} & \shortstack{PICP$_{95}$-CM\\(\%)} & \shortstack{PICP$_{95}$-CQ\\(\%)} & RMSE & \shortstack{PICP$_{95}$-BQ\\(\%)} & \shortstack{PICP$_{95}$-CM\\(\%)} & \shortstack{PICP$_{95}$-CQ\\(\%)} \\
\midrule
PCA-CD & $1.0772$ & $93.1667$ & $94.8333$ & $94.1667$ & $1.0778$ & $93.5000$ & $93.3333$ & $93.6667$ \\
AE-CD & $1.0800$ & $94.8333$ & $94.6667$ & $95.5000$ & $\mathbf{1.0740}$ & $94.3333$ & $96.0000$ & $95.0000$ \\
DRL-CD & $1.1671$ & $93.6667$ & $94.0000$ & $94.5000$ & $1.0950$ & $94.3333$ & $93.1667$ & $94.3333$ \\
Ours & $\mathbf{1.0717}$ & $95.0000$ & $95.0000$ & $95.0000$ & $\mathbf{1.0740}$ & $95.1667$ & $95.1667$ & $94.8333$ \\
\bottomrule
\end{tabular}
\end{table}

\begin{samepage}
Table~\ref{tab:simulation-I} reports the results for Model (I). Ours has the lowest mean RMSE of $1.0717$ at $r=3$. At $r=6$, Ours and AE-CD have nearly identical errors, both reported as $1.0740$. The three interval constructions for Ours all attain mean coverage $95.0000\%$ at $r=3$. At $r=6$, its BQ and CM coverages are $95.1667\%$, and its CQ coverage is $94.8333\%$. In this model with constant noise variance, Ours combines low prediction error with coverage close to the nominal level at both representation dimensions.

\end{samepage}

\begin{table}[!htb]
\centering
\small
\setlength{\tabcolsep}{2pt}
\caption{Results for Model (II).}
\label{tab:simulation-II}
\begin{tabular}{lrrrrrrrr}
\toprule
& \multicolumn{4}{c}{Model (II)--$r=3$} & \multicolumn{4}{c}{Model (II)--$r=6$} \\
\cmidrule(lr){2-5}\cmidrule(lr){6-9}
Method & RMSE & \shortstack{PICP$_{95}$-BQ\\(\%)} & \shortstack{PICP$_{95}$-CM\\(\%)} & \shortstack{PICP$_{95}$-CQ\\(\%)} & RMSE & \shortstack{PICP$_{95}$-BQ\\(\%)} & \shortstack{PICP$_{95}$-CM\\(\%)} & \shortstack{PICP$_{95}$-CQ\\(\%)} \\
\midrule
PCA-CD & $0.6089$ & $93.5000$ & $92.5000$ & $93.5000$ & $0.6016$ & $94.3333$ & $94.1667$ & $93.0000$ \\
AE-CD & $0.6121$ & $91.6667$ & $93.5000$ & $93.1667$ & $0.6072$ & $92.6667$ & $93.1667$ & $94.8333$ \\
DRL-CD & $0.8241$ & $91.0000$ & $94.3333$ & $93.6667$ & $0.6362$ & $93.0000$ & $93.8333$ & $92.6667$ \\
Ours & $\mathbf{0.6074}$ & $94.1667$ & $93.5000$ & $94.6667$ & $\mathbf{0.6015}$ & $95.6667$ & $94.5000$ & $95.0000$ \\
\bottomrule
\end{tabular}
\end{table}

\begin{samepage}
Table~\ref{tab:simulation-II} presents the results for Model (II). Ours has the lowest mean RMSE at both dimensions, decreasing from $0.6074$ at $r=3$ to $0.6015$ at $r=6$. PCA-CD is the closest competitor, with corresponding errors of $0.6089$ and $0.6016$; the difference at $r=6$ is small. The interval constructions show different coverage patterns under heteroscedastic Laplace noise. For Ours, BQ coverage increases from $94.1667\%$ to $95.6667\%$, CM coverage increases from $93.5000\%$ to $94.5000\%$, and CQ coverage increases from $94.6667\%$ to $95.0000\%$. The CQ mean therefore reaches the nominal level at the larger dimension, while CM remains below it.

\end{samepage}

\begin{table}[!htb]
\centering
\small
\setlength{\tabcolsep}{2pt}
\caption{Results for Model (III).}
\label{tab:simulation-III}
\begin{tabular}{lrrrrrrrr}
\toprule
& \multicolumn{4}{c}{Model (III)--$r=5$} & \multicolumn{4}{c}{Model (III)--$r=10$} \\
\cmidrule(lr){2-5}\cmidrule(lr){6-9}
Method & RMSE & \shortstack{PICP$_{95}$-BQ\\(\%)} & \shortstack{PICP$_{95}$-CM\\(\%)} & \shortstack{PICP$_{95}$-CQ\\(\%)} & RMSE & \shortstack{PICP$_{95}$-BQ\\(\%)} & \shortstack{PICP$_{95}$-CM\\(\%)} & \shortstack{PICP$_{95}$-CQ\\(\%)} \\
\midrule
PCA-CD & $2.7023$ & $98.0000$ & $92.6667$ & $94.5000$ & $0.6512$ & $99.1667$ & $94.3333$ & $94.6667$ \\
AE-CD & $\mathbf{2.0841}$ & $97.8333$ & $92.8333$ & $94.5000$ & $0.6954$ & $97.3333$ & $95.6667$ & $95.8333$ \\
DRL-CD & $2.5452$ & $97.5000$ & $93.6667$ & $91.5000$ & $0.7451$ & $96.3333$ & $93.8333$ & $93.5000$ \\
Ours & $2.3587$ & $96.1667$ & $93.8333$ & $94.5000$ & $\mathbf{0.6484}$ & $95.8333$ & $94.5000$ & $94.6667$ \\
\bottomrule
\end{tabular}
\end{table}

\begin{samepage}
The results for Model (III) in Table~\ref{tab:simulation-III} show a larger change in prediction error across the two representation dimensions. At $r=5$, AE-CD has the lowest mean RMSE of $2.0841$, followed by Ours with $2.3587$. At $r=10$, Ours has the lowest mean RMSE of $0.6484$, slightly below $0.6512$ for PCA-CD. Increasing $r$ also moves the interval coverages of Ours closer to $95\%$: BQ coverage changes from $96.1667\%$ to $95.8333\%$, CM from $93.8333\%$ to $94.5000\%$, and CQ from $94.5000\%$ to $94.6667\%$. These results illustrate the effect of the representation dimension on both point prediction and interval coverage in this model.

\end{samepage}

\subsection{Real-Data Experiments}\label{subsec:real-data-experiments}

We use three datasets from the UCI Machine Learning Repository. YearPredictionMSD contains 515,345 songs described by 90 audio features, with release year as the response \citep{bertinmahieux2011year}. Superconductivity contains 21,263 material samples with 81 features, with superconducting critical temperature as the response \citep{hamidieh2018superconductivity}. Protein Structure contains 45,730 candidate protein structures described by nine physicochemical features, with root mean squared deviation (RMSD) as the response \citep{rana2013protein}.

\subsubsection{Regression with Learned Representations}\label{subsec:two-stage-experiments}

We compare the four methods on YearPredictionMSD and Protein Structure using the nominal $80:16:2:1:1$ allocation described above. We use $r\in\{8,16,20,32\}$ for YearPredictionMSD and $r\in\{4,6\}$ for Protein Structure. For both datasets and all four methods, the conditional response models are trained for 2,000 epochs, with validation performed every ten epochs. Tables~\ref{tab:regression-rmse} and \ref{tab:regression-protein} report mean test RMSE and mean coverage for BQ, CM, and CQ over three random seeds.

\begin{table}[!htb]
\centering
\small
\setlength{\tabcolsep}{2pt}
\caption{Results on YearPredictionMSD.}
\label{tab:regression-rmse}
\begin{tabular}{lrrrrrrrr}
\toprule
& \multicolumn{4}{c}{Year--$r=8$} & \multicolumn{4}{c}{Year--$r=16$} \\
\cmidrule(lr){2-5}\cmidrule(lr){6-9}
Method & RMSE & \shortstack{PICP$_{95}$-BQ\\(\%)} & \shortstack{PICP$_{95}$-CM\\(\%)} & \shortstack{PICP$_{95}$-CQ\\(\%)} & RMSE & \shortstack{PICP$_{95}$-BQ\\(\%)} & \shortstack{PICP$_{95}$-CM\\(\%)} & \shortstack{PICP$_{95}$-CQ\\(\%)} \\
\midrule
PCA-CD & $10.3644$ & $95.2270$ & $94.6773$ & $94.5221$ & $10.0805$ & $95.0524$ & $94.5479$ & $94.6191$ \\
AE-CD & $10.2337$ & $94.8778$ & $94.6320$ & $94.4121$ & $10.0546$ & $95.4857$ & $94.5415$ & $94.5932$ \\
DRL-CD & $10.2875$ & $95.2335$ & $94.6708$ & $94.5997$ & $10.0520$ & $95.1365$ & $94.7096$ & $94.4638$ \\
Ours & $\mathbf{10.0811}$ & $95.7185$ & $94.8584$ & $94.7872$ & $\mathbf{9.8765}$ & $95.9255$ & $94.9942$ & $94.7808$ \\
\midrule
& \multicolumn{4}{c}{Year--$r=20$} & \multicolumn{4}{c}{Year--$r=32$} \\
\cmidrule(lr){2-5}\cmidrule(lr){6-9}
Method & RMSE & \shortstack{PICP$_{95}$-BQ\\(\%)} & \shortstack{PICP$_{95}$-CM\\(\%)} & \shortstack{PICP$_{95}$-CQ\\(\%)} & RMSE & \shortstack{PICP$_{95}$-BQ\\(\%)} & \shortstack{PICP$_{95}$-CM\\(\%)} & \shortstack{PICP$_{95}$-CQ\\(\%)} \\
\midrule
PCA-CD & $9.8264$ & $95.3822$ & $95.2464$ & $94.6191$ & $9.7259$ & $95.3046$ & $94.8196$ & $94.7290$ \\
AE-CD & $9.8339$ & $94.8260$ & $95.2335$ & $94.7161$ & $9.6409$ & $94.8713$ & $94.7614$ & $94.6708$ \\
DRL-CD & $9.9262$ & $95.6151$ & $95.1817$ & $94.7678$ & $9.6091$ & $94.9295$ & $94.8390$ & $94.5156$ \\
Ours & $\mathbf{9.6542}$ & $95.1753$ & $95.0524$ & $94.8454$ & $\mathbf{9.5459}$ & $95.2270$ & $94.8648$ & $94.7614$ \\
\bottomrule
\end{tabular}
\end{table}

\begin{samepage}
On YearPredictionMSD, Ours has the lowest mean RMSE at all four representation dimensions, as shown in Table~\ref{tab:regression-rmse}. Its error decreases from $10.0811$ at $r=8$ to $9.5459$ at $r=32$, where the closest baseline, DRL-CD, has RMSE $9.6091$. The BQ coverage of Ours ranges from $95.1753\%$ to $95.9255\%$, slightly above the nominal level. Its CM and CQ coverages range from $94.8584\%$ to $95.0524\%$ and from $94.7614\%$ to $94.8454\%$, respectively. At each dimension, the CM and CQ coverage means of Ours are closer to $95\%$ than those of the competing methods. These comparisons show consistent point prediction accuracy across the four dimensions, together with calibrated coverage means near the nominal level.

\end{samepage}

\begin{table}[!htb]
\centering
\small
\setlength{\tabcolsep}{2pt}
\caption{Results on Protein Structure.}
\label{tab:regression-protein}
\begin{tabular}{lrrrrrrrr}
\toprule
& \multicolumn{4}{c}{Protein--$r=4$} & \multicolumn{4}{c}{Protein--$r=6$} \\
\cmidrule(lr){2-5}\cmidrule(lr){6-9}
Method & RMSE & \shortstack{PICP$_{95}$-BQ\\(\%)} & \shortstack{PICP$_{95}$-CM\\(\%)} & \shortstack{PICP$_{95}$-CQ\\(\%)} & RMSE & \shortstack{PICP$_{95}$-BQ\\(\%)} & \shortstack{PICP$_{95}$-CM\\(\%)} & \shortstack{PICP$_{95}$-CQ\\(\%)} \\
\midrule
PCA-CD & $5.2696$ & $96.8705$ & $94.0320$ & $93.5226$ & $4.9182$ & $97.2344$ & $93.8137$ & $93.7409$ \\
AE-CD & $5.1697$ & $96.9432$ & $93.8865$ & $93.6681$ & $4.9876$ & $96.6521$ & $94.3959$ & $94.1776$ \\
DRL-CD & $5.1294$ & $96.6521$ & $94.6870$ & $93.7409$ & $\mathbf{4.6720}$ & $96.5793$ & $94.5415$ & $94.0320$ \\
Ours & $\mathbf{5.1292}$ & $96.2882$ & $94.7598$ & $93.6681$ & $4.8544$ & $97.0160$ & $94.9054$ & $94.2504$ \\
\bottomrule
\end{tabular}
\end{table}

On Protein Structure, Table~\ref{tab:regression-protein} shows that Ours has the lowest mean RMSE at $r=4$, with $5.1292$, closely followed by DRL-CD with $5.1294$. At $r=6$, DRL-CD achieves the lowest mean RMSE of $4.6720$, and Ours ranks second with $4.8544$, ahead of PCA-CD and AE-CD. The BQ coverages of Ours are $96.2882\%$ and $97.0160\%$, above the nominal level at both dimensions. Its CM coverages are $94.7598\%$ and $94.9054\%$, close to $95\%$, while its CQ coverages are $93.6681\%$ and $94.2504\%$, below the nominal level.

\subsubsection{Comparison with Semi-Supervised Regression Methods}\label{subsec:ssl-experiments}

We next compare Ours with VAT and Mean Teacher on Superconductivity and Protein Structure. Both baselines incorporate unlabeled observations through prediction consistency. VAT penalizes changes in predictions under locally adverse input perturbations, whose directions are determined without response labels \citep{miyato2019vat}. Mean Teacher uses an exponential moving average of the student weights to construct a teacher model and encourages agreement between their predictions under perturbations \citep{tarvainen2017mean}. We adapt both methods to scalar response regression to compare how the methods use unlabeled data for point prediction.

For this comparison, each dataset is split in the ratio $80:16:2:2$ into unlabeled covariate, labeled fitting, validation, and test subsets. Within each random seed, all methods use the same split. Each model is trained for 2,000 epochs, with validation performed after every epoch. We use $r\in\{8,16,20,32\}$ for Ours on Superconductivity and $r\in\{4,6\}$ on Protein Structure. Table~\ref{tab:semisupervised-rmse} reports the arithmetic mean of test RMSE over three random seeds. Super and Protein denote the two datasets, the dimension $r$ is included in each Ours method name, and the lowest mean within each dataset is shown in bold.

\begin{table}[!htb]
\centering
\caption{Semi-supervised regression results.}
\label{tab:semisupervised-rmse}
\begin{tabularx}{0.85\linewidth}{lXr}
\toprule
Dataset & Method & RMSE \\
\midrule
Super & VAT & 15.6873 \\
 & Mean Teacher & 15.3338 \\
 & Ours ($r=8$) & 16.6614 \\
 & Ours ($r=16$) & 14.7608 \\
 & Ours ($r=20$) & 14.8533 \\
 & Ours ($r=32$) & \textbf{14.1863} \\
\midrule
Protein & VAT & 4.7546 \\
 & Mean Teacher & 4.9474 \\
 & Ours ($r=4$) & 4.9828 \\
 & Ours ($r=6$) & \textbf{4.5831} \\
\bottomrule
\end{tabularx}
\end{table}

\begin{samepage}
Table~\ref{tab:semisupervised-rmse} shows that the prediction accuracy of Ours depends on the representation dimension. On Superconductivity, Ours attains its lowest mean RMSE of $14.1863$ at $r=32$, compared with $16.6614$ at $r=8$. At the intermediate dimensions, its mean RMSE is $14.7608$ at $r=16$ and $14.8533$ at $r=20$, so the error at $r=16$ is slightly lower than at $r=20$. At $r\in\{16,20,32\}$, Ours outperforms Mean Teacher and VAT, whose mean RMSE values are $15.3338$ and $15.6873$, respectively. On Protein Structure, the mean RMSE of Ours decreases from $4.9828$ at $r=4$ to $4.5831$ at $r=6$, below $4.7546$ for VAT and $4.9474$ for Mean Teacher. Among the configurations considered, Ours attains the lowest mean RMSE on both datasets.

\end{samepage}

\section{Conclusion}\label{sec:discussion}
We develop a diffusion semi-supervised framework for estimating conditional response laws. First, we jointly learn an encoder and a score network from $N$ covariate observations using denoising score matching with a whitening penalty. We then fix the encoder and estimate the response score from an independent sample of $n$ labeled observations.
With diffusion times for representation learning, the expected joint excess loss and the expected squared encoding error are both bounded by $\widetilde{\mathcal{O}}(N^{-\frac{\beta_I}{d_W+\beta_I}})$. The downstream bound accounts for both the error in the learned encoder and the error from fitting the response model with labeled data. For scalar responses, the expected integrated squared score error and the expected squared total variation error of the fitted law are both bounded by
$\widetilde{\mathcal{O}}(N^{-\frac{\beta_I}{d_W+\beta_I}}+n^{-\frac{2\beta_{II}}{2\beta_{II}+1+r}}).$
The diffusion times and EM step size for response generation keep the errors from Gaussian initialization, early-stopping, and discretization within the labeled sample rate.
For $N\gtrsim n^{\frac{2\beta_{II}(d_W+\beta_I)}{\beta_I(2\beta_{II}+1+r)}}$, the representation learning term is no larger than the labeled sample term, and the bound reduces to $\widetilde{\mathcal{O}}(n^{-\frac{2\beta_{II}}{2\beta_{II}+1+r}})$. Under the stated conditions, this rate bounds the mean squared errors of the conditional mean and fixed level quantile estimators and the expected squared uniform error of the conditional CDF estimator. It also bounds the expected squared maximum endpoint error of the central prediction interval and the expected squared deviation of its true conditional mass from $1-\alpha$. Using $m$ generated responses adds an $\mathcal{O}(m^{-1})$ term. Under the stated calibration conditions, the split conformal intervals have finite-sample marginal coverage at least $1-\alpha$. Future work could weaken the encoder identification condition, allow dependent training samples, and develop more efficient reverse diffusion discretizations.

\appendix
\section*{Appendix}\label{append}

This appendix contains the proofs of the theoretical results. Section~\ref{sec:error-1} establishes the representation learning loss bound. Section~\ref{app:stage2-proofs} proves the conditional response score and distributional error bounds, followed by the results on conditional estimation. Section~\ref{sec:auxiliary-results} collects the auxiliary inequalities used in these proofs.

\startcontents[appendix]
\printcontents[appendix]{l}{1}{\subsection*{Table of Contents}\setcounter{tocdepth}{2}}

\section{Proofs for
Section \ref{sec:theory-stage1}  and Section \ref{sec:stage1-sketch}
}\label{sec:error-1}
{We first establish the conditional projection identity and the loss decomposition, and then bound the statistical, approximation, and whitening terms. We combine these bounds to prove Theorem~\ref{thm:main-1}.}

\subsection{Proof of Lemma~\ref{lem:decomposition-1}}\label{appendix:stage-1-dec}

We compare the losses at the same encoder $E$. With $\phi_{\sigma_t}$ the density of $\mathcal N(0,\sigma_t^2 I_{d_W})$, the density of $W_t$ given $E(W_0)=z$ is
\[
p_t^E(w| z) =\E\bigl[\phi_{\sigma_t}(w-m_tW_0)| E(W_0)=z\bigr].
\]
Since $p_t^E(w| z)>0$, differentiating the kernel and dividing by the density gives
\[
\begin{aligned}
b_E^*(t,w,z) &=-\frac{\E[(w-m_tW_0)\phi_{\sigma_t}(w-m_tW_0)| E(W_0)=z]} {\sigma_t^2p_t^E(w| z)}\\
&=-\frac{w-m_t\E[W_0| t,W_t=w,E(W_0)=z]}{\sigma_t^2}.
\end{aligned}
\]
Substituting $W_t=m_tW_0+\sigma_t U$, we obtain the conditional projection
\[
b_E^*(t,W_t,E(W_0))=-\E\Bigl[\frac{U}{\sigma_t} \Bigm| t,W_t,E(W_0)\Bigr].
\]
The residual also gives the profiled risk,
\[
\mathcal R_I(b_E^*,E) =\E\biggl[ \frac{m_t^2}{\sigma_t^4} \norm{W_0-\E[W_0| t,W_t,E(W_0)]}^2 \biggr].
\]
Evaluating both scores at $(t,W_t,E(W_0))$, we obtain a zero cross term in the squared loss:
\[
\E\Bigl\langle b-b_E^*, b_E^*+\frac{U}{\sigma_t}\Bigr\rangle =\E\Bigl\langle b-b_E^*,  \E\Bigl[b_E^*+\frac{U}{\sigma_t} \Bigm| t,W_t,E(W_0)\Bigr]\Bigr\rangle =0.
\]
Thus, we have $\mathcal L_I(b,E)-\mathcal L_I(b_E^*,E)=\E\norm{b-b_E^*}^2$.
Adding $\mathcal L_I(b_E^*,E)-\mathcal L_I(b^*,E^*)$ proves the population identity.

For the fitted pair, we insert the empirical objective and compare with a deterministic $(b,E)$ to obtain
\[
\begin{aligned}
\mathcal L_I(\widehat b,\widehat E)-\mathcal L_I(b^*,E^*)&\le \mathcal L_I(b,E)-\mathcal L_I(b^*,E^*)\\
&~~+(\mathcal R_I-\widehat{\mathcal R}_I)(\widehat b,\widehat E) +\lambda(\mathcal P-\widehat{\mathcal P})(\widehat E)\\
&~~+(\widehat{\mathcal R}_I-\mathcal R_I)(b,E) +\lambda(\widehat{\mathcal P}-\mathcal P)(E).
\end{aligned}
\]
The fitted risk deviation splits at $\mathcal R_{I,\mathbb D_W}$.
At the comparison, $\E\widehat{\mathcal R}_I(b,E)=\mathcal R_I(b,E)$.
For the penalty bias, write $\mu_E,M_E$ for the mean and second raw moment of $E(W_0)$, with sample versions $\widehat\mu_E,\widehat M_E$.
Since $E(W_0)\in[-K,K]^r$, we have
\[
\begin{aligned}
\E(\widehat\mu_E-\mu_E)=0,~ \E(\widehat M_E-M_E)=0,~
\E\norm{\widehat\mu_E-\mu_E}^2+\E\|\widehat M_E-M_E\|_F^2 \lesssim N^{-1}.
\end{aligned}
\]
Apply the first-order expansion of $\|\mu\|_2^2+\|M-\mu\mu^\top-I_r\|_F^2$ at $(\mu_E,M_E)$.
The linear term has mean zero, and the remainder is bounded by
\[
C\Bigl(\norm{\widehat\mu_E-\mu_E}^2+\|\widehat M_E-M_E\|_F^2\Bigr).
\]
Consequently $\bigl|\E\widehat{\mathcal P}(E)-\mathcal P(E)\bigr| \lesssim N^{-1}$. Taking expectations in the empirical comparison gives \eqref{eq:decomp}.

\subsection{Proof of Lemma~\ref{lem:statistical-stage-1}}

In the one-observation formulas below, $b$ and $b^*$ denote the values at $(t,W_t,E(W_0))$ and $(t,W_t,E^*(W_0))$, respectively.
Evaluating $b_E^*$ and $b$ at the same $z=E(W_0)$ and splitting the difference, we obtain
\[
\begin{aligned}
\E\norm{b-b^*}^2 &\le 2\E\norm{b-b_E^*}^2+2\E\norm{b_E^*-b^*}^2\\
&\lesssim \underbrace{\mathcal L_I(b,E)-\mathcal L_I(b_E^*,E)}_{\text{projection}} +\underbrace{\mathcal L_I(b_E^*,E)-\mathcal L_I(b^*,E^*)}_{\text{score stability}}\\
&=\mathcal L_I(b,E)-\mathcal L_I(b^*,E^*).
\end{aligned}
\]
The conditional Gaussian formula in Appendix~\ref{appendix:stage-1-dec} gives the reference residual bound
\[
\norm{b^*+\frac{U}{\sigma_t}} =\frac{m_t}{\sigma_t^2} \norm{\E[W_0| t,W_t,E^*(W_0)]-W_0} \lesssim 1.
\]
Write $\ell(b,E)=\norm{b+\frac{U}{\sigma_t}}^2$ for the loss of one observation. Expanding around the reference residual gives
\[
\ell(b,E)-\ell(b^*,E^*) =\norm{b-b^*}^2+ 2\Bigl\langle b-b^*, b^*+\frac{U}{\sigma_t}\Bigr\rangle .
\]
On $\|U\|_2\le C\sqrt{\log N}$, using the score envelope, we obtain
\[
\bigl|\ell(b,E)-\ell(b^*,E^*)\bigr|\lesssim\log N,\qquad \bigl|\ell(b,E)-\ell(b^*,E^*)\bigr|^2 \lesssim(\log N)\norm{b-b^*}^2.
\]
Outside this event, the contrast has envelope $C(\log N+\|U\|_2^2)$. For a sufficiently large clipping radius, we have
\[
\E\bigl[(\log N+\|U\|_2^2) \mathbf 1\bigl(\|U\|_2>C\sqrt{\log N}\bigr)\bigr] \lesssim N^{-2}.
\]
The two sampling deviations in \eqref{eq:sample} add to $(\mathcal R_I-\widehat{\mathcal R}_I)(b,E)$. We group the perturbations by observation and write
\[
V_i(b,E)=\frac{1}{m_1}\sum_{j=1}^{m_1}\bigl(\ell_{ij}(b,E)-\ell_{ij}(b^*,E^*)\bigr)\mathbf 1\bigl(\|U_{ij}\|_2\le C\sqrt{\log N}\bigr),
\]
where $\ell_{ij}$ is the loss $\ell$ evaluated at perturbation $j$ of $W_{0,i}$. The $N$ observation blocks are independent, and $|V_i(b,E)|\lesssim\log N$. Squaring the average within one block gives
\[
\begin{aligned}
\operatorname{Var} V_i(b,E)
&\le \frac{1}{m_1}\sum_{j=1}^{m_1}\E\Bigl[\bigl|\ell_{ij}(b,E)-\ell_{ij}(b^*,E^*)\bigr|^2\mathbf 1\bigl(\|U_{ij}\|_2\le C\sqrt{\log N}\bigr)\Bigr]\\
&\lesssim(\log N)\E\norm{b-b^*}^2\\
&\lesssim(\log N)\bigl(\mathcal L_I(b,E)-\mathcal L_I(b^*,E^*)\bigr).
\end{aligned}
\]
For a deterministic pair, put $a=\mathcal L_I(b,E)-\mathcal L_I(b^*,E^*)\ge0$. With probability at least $1-e^{-u}$, Bernstein's inequality gives
\[
\E V_i(b,E)-\frac{1}{N}\sum_{i=1}^N V_i(b,E) \le C\sqrt{\frac{a u\log N}{N}}+\frac{C u\log N}{N}.
\]
To pass to the fitted pair, we cover the encoder on its input support and the score on its clipped input domain. Under the depth, width, and parameter bounds, the Lipschitz constants in the network inputs and parameters are at most $\exp((\log N)^C)$. Combining the two cover errors, we obtain
\[\norm{b(t,w,E(w_0))-b'(t,w,E'(w_0))}\le\|b-b'\|_\infty+\exp((\log N)^C)\|E-E'\|_\infty.\]
Use a parameter mesh of order $N^{-2}\exp(-(\log N)^C)$, with $C$ large enough to ensure $N^{-2}$ accuracy for both the composed score and the encoder. Choose a member of the class from each nonempty grid cell. The layer widths and depths are polynomial in $N$, so specifying the positions of the nonzero parameters costs $\mathcal{O}(\log N)$ per parameter. Counting the parameter positions and grid values gives a cover of size $M$ with
\[
\log M\lesssim (\mathcal S_b+\mathcal S_E)(\log N)^C=\widetilde{\mathcal{O}}(N_I^{d_W}),
\]
since $\frac{1+d_W+r}{2}\le d_W$.
Use $u+\log M$ in Bernstein's bound and apply $C\sqrt{a x}\le \frac{1}{4}a+C'x$ at the cover centers. For $(b,E)$ and its center $(b',E')$, using the output bound and $\sigma_t\ge\sigma_{T_0}>0$, we obtain
\[
\bigl|\ell(b,E)-\ell(b',E')\bigr|\lesssim N^{-2}\bigl(\sqrt{\log N}+\|U\|_2\bigr).
\]
The representation mean and covariance vary by $\mathcal{O}(N^{-2})$ within each cell. Averaging the loss difference and using the truncation in $V_i$, we obtain
\[
\bigl|\mathcal L_I(b,E)-\mathcal L_I(b',E')\bigr|+\bigl|\E V_i(b,E)-\E V_i(b',E')\bigr|+\max_i\bigl|V_i(b,E)-V_i(b',E')\bigr|\lesssim N^{-2}\sqrt{\log N}.
\]
Thus, with probability at least $1-e^{-u}$, uniformly in $b,E$, we have
\[
\E V_i(b,E)-\frac{1}{N}\sum_{i=1}^{N}V_i(b,E) \le \frac{1}{4}\bigl(\mathcal L_I(b,E)-\mathcal L_I(b^*,E^*)\bigr)+\frac{C(\log N)(\log M+u)}{N} +\widetilde{\mathcal{O}}(N^{-2}).
\]
Evaluate the uniform bound at $(\widehat b,\widehat E)$ and integrate $e^{-u}$. The inner expectation in the display below is the population block mean evaluated at the fitted pair.
\[
\begin{aligned}
&\E\left[\left(\E V_1(b,E)-\frac{1}{N}\sum_{i=1}^{N}V_i(b,E)\right)\bigg|_{(b,E)=(\widehat b,\widehat E)}\right]\\
&\qquad\le \frac{1}{4}\E\bigl(\mathcal L_I(\widehat b,\widehat E)-\mathcal L_I(b^*,E^*)\bigr)+\frac{C(\log N)(1+\log M)}{N}+\widetilde{\mathcal{O}}(N^{-2}).
\end{aligned}
\]
Let $V_i^0$ be the average in $V_i$ without truncation. The uniform tail envelope gives
\[
\E\sup_{b,E}\bigl|V_i^0(b,E)-V_i(b,E)\bigr|
\lesssim \frac{1}{m_1}\sum_{j=1}^{m_1}\E\bigl[(\log N+\|U_{ij}\|_2^2)\mathbf 1\bigl(\|U_{ij}\|_2>C\sqrt{\log N}\bigr)\bigr]\lesssim N^{-2}.
\]
Thus replacing $V_i$ by $V_i^0$ costs $\mathcal{O}(N^{-2})$ in expectation for both the population and sample means. For each $(b,E)$,
\[
(\mathcal R_I-\widehat{\mathcal R}_I)(b,E)=\E V_1^0(b,E)-\frac{1}{N}\sum_{i=1}^{N}V_i^0(b,E)+(\mathcal R_I-\widehat{\mathcal R}_I)(b^*,E^*).
\]
The last deviation has mean zero. Evaluating at the fitted pair and using $\log M=\widetilde{\mathcal{O}}(N_I^{d_W})$ gives
\[\E(\mathcal R_I-\widehat{\mathcal R}_I)(\widehat b,\widehat E)\le \frac{1}{4}\E\bigl(\mathcal L_I(\widehat b,\widehat E)-\mathcal L_I(b^*,E^*)\bigr)+\widetilde{\mathcal{O}} \left(\frac{N_I^{d_W}}{N}\right),\]
This establishes \eqref{eq:sample}.

\subsection{Proof of Lemma~\ref{lem:approximation-stage-1}}\label{app:approximation-proof}

For the encoder, map the unit cube onto $[-C,C]^{d_W}$ by $x\mapsto 2Cx-C\mathbf 1$. Choose a constant $A_E\ge1$ that bounds the H\"older norms of the rescaled coordinates $g_j(x)=E_j^*(2Cx-C\mathbf 1)$, $j=1,\ldots,r$. Set $\varepsilon_E=N_I^{-\beta_I}/(2A_E)\in(0,1/2)$. By Lemma~\ref{lem:approximation-stage-1Error}, applied to $g_j/A_E$ with $\varepsilon=\varepsilon_E$, we obtain scalar ReLU networks $\psi_j$ satisfying $\|g_j/A_E-\psi_j\|_\infty\le\varepsilon_E$, with depth $\mathcal{O}(\log N_I)$, sparsity $\mathcal{O}(N_I^{d_W}\log N_I)$, and parameter bound $\mathcal{O}(N_I^{d_W})$. After deleting zero and unused neurons, the width is at most the sparsity plus the input and output dimensions. Run the $r$ networks in parallel, padding their scalar outputs with positive and negative channels if their depths differ, and apply the inverse affine input map. Define
$$E_j(w_0)=\clip\left(A_E\psi_j\left(\frac{w_0+C\mathbf 1}{2C}\right),-K,K\right),~~j=1,\ldots,r.$$
The clipping map is $\clip(x,-K,K)=-K+(x+K)_+-(x-K)_+$, and $|\clip(x,-K,K)-y|\le|x-y|$ for $y\in[-K,K]$. Since $r,A_E,C,K$ are fixed, the affine maps, padding, and clipping preserve the stated depth, sparsity, and parameter orders. The width is $\mathcal{O}(N_I^{d_W}\log N_I)$, so $E\in\mathcal E$ under the budgets in Section~\ref{sec:theory-stage1}, and
$$\sup_{w_0\in[-C,C]^{d_W}}\norm{E(w_0)-E^*(w_0)}\lesssim N_I^{-\beta_I}.$$
Substituting $W_t=m_tW_0+\sigma_tU$ into the Gaussian formula in Appendix~\ref{appendix:stage-1-dec} gives
\[
b^*(t,W_t,E^*(W_0))+\frac{U}{\sigma_t}=\frac{m_t}{\sigma_t^2}\Bigl(\E[W_0| t,W_t,E^*(W_0)]-W_0\Bigr).
\]
Since $W_0$ is bounded, $m_t\le1$, and $\sigma_t^2\ge\sigma_{T_0}^2>0$, we have
\[
\norm{b^*(t,W_t,E^*(W_0))+\frac{U}{\sigma_t}}\le\frac{2C\sqrt{d_W}}{\sigma_{T_0}^2}.
\]
The Lipschitz bound with respect to $z$ gives
\[
\norm{b^*(t,W_t,E(W_0))-b^*(t,W_t,E^*(W_0))}\lesssim \norm{E(W_0)-E^*(W_0)}\lesssim N_I^{-\beta_I}.
\]
Write $x=b^*(t,W_t,E(W_0))$ and $y=b^*(t,W_t,E^*(W_0))$. Expanding the risks gives
\[
\mathcal R_I(b^*,E)-\mathcal R_I(b^*,E^*)=2\E\left\langle y+\frac{U}{\sigma_t},x-y\right\rangle+\E\norm{x-y}^2.
\]
Applying the residual and score bounds to the two terms gives
\[
\bigl|\mathcal R_I(b^*,E)-\mathcal R_I(b^*,E^*)\bigr|\lesssim N_I^{-\beta_I}+N_I^{-2\beta_I}.
\]
Use the moments $\mu_E$, $M_E$, and $\Sigma_E=M_E-\mu_E\mu_E^\top$ from Appendix~\ref{appendix:stage-1-dec}. The encoder approximation gives
\[
\norm{\mu_E-\mu_{E^*}}\le\E\norm{E(W_0)-E^*(W_0)}\lesssim N_I^{-\beta_I}.
\]
For vectors $x,y$, write $xx^\top-yy^\top=(x-y)x^\top+y(x-y)^\top$. This gives
\[
\|xx^\top-yy^\top\|_F\le(\|x\|_2+\|y\|_2)\|x-y\|_2.
\]
Since $E(W_0)$ and $E^*(W_0)$ have norms at most $K\sqrt r$, we have
\[
\|M_E-M_{E^*}\|_F\le2K\sqrt r \E\norm{E(W_0)-E^*(W_0)}\lesssim N_I^{-\beta_I}.
\]
Applying the same bound to the means gives
\[
\|\mu_E\mu_E^\top-\mu_{E^*}\mu_{E^*}^\top\|_F\le2K\sqrt r \norm{\mu_E-\mu_{E^*}}\lesssim N_I^{-\beta_I}.
\]
Subtracting the mean terms from the second moments, we obtain
\[
\|\Sigma_E-\Sigma_{E^*}\|_F\le\|M_E-M_{E^*}\|_F+\|\mu_E\mu_E^\top-\mu_{E^*}\mu_{E^*}^\top\|_F\lesssim N_I^{-\beta_I}.
\]
Expanding the penalty, we obtain
\[
\begin{aligned}
\mathcal P(E)-\mathcal P(E^*)&=2\langle\mu_{E^*},\mu_E-\mu_{E^*}\rangle+\norm{\mu_E-\mu_{E^*}}^2\\
&\quad+2\langle\Sigma_{E^*}-I_r,\Sigma_E-\Sigma_{E^*}\rangle_F+\|\Sigma_E-\Sigma_{E^*}\|_F^2.
\end{aligned}
\]
Combining the mean and covariance bounds gives
\[
\bigl|\mathcal P(E)-\mathcal P(E^*)\bigr|\lesssim\sqrt{\mathcal P(E^*)}N_I^{-\beta_I}+N_I^{-2\beta_I}.
\]
Since $E^*(W_0)\in[-K,K]^r$, we have $\mathcal P(E^*)=\mathcal{O}(1)$. When $\mathcal P(E^*)=0$, we have $\mu_{E^*}=0$ and $\Sigma_{E^*}=I_r$, and hence $\mathcal P(E)\lesssim N_I^{-2\beta_I}$. For $0\le\lambda\le1$, we obtain
\[
\begin{aligned}
\mathcal L_I(b^*,E)-\mathcal L_I(b^*,E^*)&=\mathcal R_I(b^*,E)-\mathcal R_I(b^*,E^*)+\lambda\bigl(\mathcal P(E)-\mathcal P(E^*)\bigr)\\
&\lesssim N_I^{-\beta_I}.
\end{aligned}
\]
For $\mathcal L(E^*(W_0))$-almost every $z$, the conditional law of $W_0$ is supported on the covariate support box and its Gaussian convolution has positive density. Appendix~\ref{appendix:stage-1-dec} gives
\[b^*(t,w,z)=\frac{m_t\E[W_0| t,W_t=w,E^*(W_0)=z]-w}{\sigma_t^2}.\]
The posterior mean has norm at most $C\sqrt{d_W}$. By Fubini's theorem, positivity of the density, and continuity in $t,w$, we can choose a $z_0$ where the formula agrees with the extension for every $t,w$. For $z\in[-K,K]^r$, we have
\[\norm{b^*(t,w,z)}\le \norm{b^*(t,w,z_0)}+C\norm{z-z_0}\lesssim 1+\norm{w}.\]
Write $N_I\lesssim N^a$ for $a>0$. Take $R=C\sqrt{\log N}$ and an output clipping radius $F_R\asymp1+R$ containing every coordinate of the target on $[-R,R]^{d_W}$.
For the score, set $q=1+d_W+r$ and define the affine map from the unit cube to the clipped box by
$$\mathcal T_N(x_t,x_w,x_z)=\bigl(T_0+(T-T_0)x_t,2Rx_w-R\mathbf 1,2Kx_z-K\mathbf 1\bigr).$$
Write $\beta_I=k+\alpha$, $k\in\mathbb N_0$, $0<\alpha\le1$. Rescaling multiplies derivatives of order $j\le k$ by at most a constant multiple of $(1+R)^j$, and the H\"older seminorm of the derivatives of order $k$ by at most a constant multiple of $(1+R)^{\beta_I}$. By Assumption~\ref{ass:conditional-score-regularity}, we may choose $A_N\ge\max\{1,F_R\}$ bounding the H\"older norms of all coordinates of $b^*\circ\mathcal T_N$, with $A_N\lesssim(\log N)^C$ for $C>0$.
Set $\varepsilon_b=N_I^{-\beta_I/2}/(2A_N)\in(0,1/2)$. By Lemma~\ref{lem:approximation-stage-1Error}, applied to each coordinate of $(b^*\circ\mathcal T_N)/A_N$ with $\varepsilon=\varepsilon_b$, we obtain scalar networks with depth $\mathcal{O}(\log(1/\varepsilon_b))=\mathcal{O}(\log N)$, sparsity $\mathcal{O}(\varepsilon_b^{-q/\beta_I}\log(1/\varepsilon_b))$, and parameter bound $\mathcal{O}(\varepsilon_b^{-q/\beta_I})$. Delete zero and unused neurons, run the $d_W$ coordinate networks in parallel, and pad their scalar outputs as for the encoder. Compose with $\mathcal T_N^{-1}$, clipping each normalized state input to $[0,1]$, multiply the outputs by $A_N$, and clip them to $[-F_R,F_R]$. The input maps use bounded coefficients, and the output scaling and clipping increase the parameter bound by at most a fixed multiple of $A_N$. The affine maps and clipping add at most $\mathcal{O}(1)$ layers and preserve the sparsity order. The resulting network has
$$\mathcal D=\mathcal{O}(\log N),~~\mathcal W,\mathcal S=\mathcal{O}\left(A_N^{q/\beta_I}N_I^{q/2}\log N\right),~~\mathcal B=\mathcal{O}\left(A_N^{1+q/\beta_I}N_I^{q/2}\right).$$
Since $A_N$ is at most polylogarithmic and $N_I$ is at most polynomial in $N$, we obtain $\mathcal W,\mathcal S=\widetilde{\mathcal{O}}(N_I^{q/2})$ and $\log(1+\mathcal B)=\mathcal{O}(\log N)$, within the budgets for $\mathcal F_b$. Here $r<d_W$ ensures $q/2\le d_W$. Since output clipping preserves the approximation error on the clipped box, we have
$$\sup_{\substack{t\in[T_0,T],\|w\|_\infty\le R,z\in[-K,K]^r}}\norm{b(t,w,z)-b^*(t,w,z)}\lesssim A_N\varepsilon_b\lesssim N_I^{-\beta_I/2}.$$
At $E(W_0)\in[-K,K]^r$, this gives
\[\E\Bigl[\norm{b(t,W_t,E(W_0))-b^*(t,W_t,E(W_0))}^2 \mathbf 1_{\{\|W_t\|_\infty\le R\}}\Bigr]\lesssim N_I^{-\beta_I}.\]
On $\|W_t\|_\infty>R$, the network and target have norm bounds $C\sqrt{\log N}$ and $C(1+\|W_t\|_2)$. Thus the squared error contribution is at most $C \E[(1+\log N+\|W_t\|_2^2)\mathbf 1_{\{\|W_t\|_\infty>R\}}]$. Since $\|W_t\|_\infty\le C+\|U\|_\infty$, the Gaussian tail gives
\[
\Pr(\|W_t\|_\infty>R)\le \Pr(\|U\|_\infty>R-C)\le 2d_W\exp\left(-\frac{(R-C)^2}{2}\right).
\]
The fourth moment $\E\|U\|_2^4=d_W(d_W+2)$ then gives
\[
\E\bigl[\|U\|_2^2\mathbf 1_{\{\|W_t\|_\infty>R\}}\bigr]\le\bigl(d_W(d_W+2)\bigr)^{\frac12}\Pr(\|W_t\|_\infty>R)^{\frac12}\lesssim \exp\left(-\frac{(R-C)^2}{4}\right).
\]
Use $\|W_t\|_2^2\le 2d_W C^2+2\|U\|_2^2$. Choose the multiplier in $R$ so that $\frac{(R-C)^2}{4}\ge(a\beta_I+2)\log N$, where $C$ in $R-C$ is the support radius. We then have
\[
\begin{aligned}
\E\bigl[(1+\log N+\|W_t\|_2^2)\mathbf 1_{\{\|W_t\|_\infty>R\}}\bigr]&\lesssim (1+\log N)\exp\left(-\frac{(R-C)^2}{4}\right)\\
&\lesssim N^{-a\beta_I-1}\lesssim N_I^{-\beta_I}.
\end{aligned}
\]
Combining the two regions, we obtain
\[\E\norm{b(t,W_t,E(W_0))-b^*(t,W_t,E(W_0))}^2\lesssim N_I^{-\beta_I}.\]
Evaluate all scores below at $(t,W_t,E(W_0))$. Projection gives
\[
\mathcal L_I(b,E)-\mathcal L_I(b_E^*,E)=\E\norm{b-b_E^*}^2.
\]
The same identity at $b^*$ gives
\[
\mathcal L_I(b^*,E)-\mathcal L_I(b_E^*,E)=\E\norm{b^*-b_E^*}^2.
\]
Splitting $b-b_E^*$ at $b^*$ in the first identity gives
\[
\begin{aligned}
\mathcal L_I(b,E)-\mathcal L_I(b^*,E^*)
&=\E\norm{b-b_E^*}^2+\mathcal L_I(b_E^*,E)-\mathcal L_I(b^*,E^*)\\
&\le 2\E\norm{b-b^*}^2+2\E\norm{b^*-b_E^*}^2+\mathcal L_I(b_E^*,E)-\mathcal L_I(b^*,E^*)\\
&=2\E\norm{b-b^*}^2+2\bigl(\mathcal L_I(b^*,E)-\mathcal L_I(b^*,E^*)\bigr)\\
&\quad-\bigl(\mathcal L_I(b_E^*,E)-\mathcal L_I(b^*,E^*)\bigr).
\end{aligned}
\]
By Assumption~\ref{ass:identification}, the subtracted gap is nonnegative. Using the approximation and risk bounds, we obtain
\[
\mathcal L_I(b,E)-\mathcal L_I(b^*,E^*)\le 2\E\norm{b-b^*}^2+2\bigl(\mathcal L_I(b^*,E)-\mathcal L_I(b^*,E^*)\bigr)\lesssim N_I^{-\beta_I}.
\]
This proves \eqref{eq:approx}.

\subsection{Proof of Lemma~\ref{lem:whitening}}\label{app:whitening-proof}
Use the moments from Appendix~\ref{appendix:stage-1-dec}. Centering the empirical covariance at $\mu_E$ gives
\[
\begin{aligned}
\widehat\Sigma_E-\Sigma_E&=\frac{1}{N}\sum_{i=1}^N\Bigl[(E(W_{0,i})-\mu_E)(E(W_{0,i})-\mu_E)^\top-\Sigma_E\Bigr]\\
&~~-(\widehat\mu_E-\mu_E)(\widehat\mu_E-\mu_E)^\top.
\end{aligned}
\]
Expanding the squared deviations in the penalty, we obtain
\[
\widehat{\mathcal P}(E)-\mathcal P(E)=2\langle\mu_E,\widehat\mu_E-\mu_E\rangle+2\langle\Sigma_E-I_r,\widehat\Sigma_E-\Sigma_E\rangle_F+\norm{\widehat\mu_E-\mu_E}^2+\|\widehat\Sigma_E-\Sigma_E\|_F^2.
\]
Set
\[
h_E(w)=2\langle\mu_E,E(w)-\mu_E\rangle+2\bigl\langle\Sigma_E-I_r,(E(w)-\mu_E)(E(w)-\mu_E)^\top-\Sigma_E\bigr\rangle_F .
\]
Substitution gives
\[
\begin{aligned}
\widehat{\mathcal P}(E)-\mathcal P(E)-\frac{1}{N}\sum_{i=1}^N h_E(W_{0,i})
&=\norm{\widehat\mu_E-\mu_E}^2+\|\widehat\Sigma_E-\Sigma_E\|_F^2\\
&~~-2\bigl\langle\Sigma_E-I_r,(\widehat\mu_E-\mu_E)(\widehat\mu_E-\mu_E)^\top\bigr\rangle_F .
\end{aligned}
\]
The absolute value is bounded by $C(\norm{\widehat\mu_E-\mu_E}^2+\|\widehat\Sigma_E-\Sigma_E\|_F^2)$ since $\|\Sigma_E-I_r\|_F\lesssim1$.
Take the $N^{-2}$ encoder cover of size $M$ used in the proof of Lemma~\ref{lem:statistical-stage-1}, with $\log M=\widetilde{\mathcal{O}}(N_I^{d_W})$. 
The population and empirical means and raw second moments are Lipschitz in the uniform encoder norm on the covariate support, using the uniform bound on encoder outputs and 
$$\|xx^\top-yy^\top\|_F\le(\|x\|_2+\|y\|_2)\|x-y\|_2.$$
Using $\Sigma_E=M_E-\mu_E\mu_E^\top$ and its sample analogue, we obtain the same Lipschitz control for the covariance deviations and hence
\[\|\widehat\Sigma_E-\Sigma_E\|_F\lesssim \|\widehat M_E-M_E\|_F+\norm{\widehat\mu_E-\mu_E}.\] Applying Hoeffding's inequality over the $M$ centers and $r+r^2$ bounded moment coordinates and then extending to $\mathcal E$, with probability at least $1-e^{-u}$, we obtain
\[\sup_{E\in\mathcal E}\bigl(\norm{\widehat\mu_E-\mu_E}+\|\widehat\Sigma_E-\Sigma_E\|_F\bigr)\lesssim\sqrt{\frac{1+\log M+u}{N}}+N^{-2}.\]
Squaring and integrating the tail gives
\[\E\sup_{E\in\mathcal E}\bigl(\norm{\widehat\mu_E-\mu_E}^2+\|\widehat\Sigma_E-\Sigma_E\|_F^2\bigr)\lesssim\frac{1+\log M}{N}.\]
The summands satisfy $\E h_E(W_0)=0$ and $\|h_E\|_\infty\lesssim1$. For $O^\top O=I_r$, by the identities $\mu_{OE^*}=O\mu_{E^*}$ and $\Sigma_{OE^*}-I_r=O(\Sigma_{E^*}-I_r)O^\top$, we have $h_{OE^*}=h_{E^*}$. For any two encoders $E,F$ with uniformly bounded outputs, using the raw moment differences and covariance identity, we obtain
\[\norm{\mu_E-\mu_F}+\|M_E-M_F\|_F+\|\Sigma_E-\Sigma_F\|_F\lesssim \E\norm{E(W_0)-F(W_0)}.\]
Applying the outer product bound to the centered encoder outputs in $h_E-h_F$ gives
\[|h_E(w)-h_F(w)|\lesssim \norm{E(w)-F(w)}+\norm{\mu_E-\mu_F}+\|\Sigma_E-\Sigma_F\|_F.\]
Using $F=OE^*$, $h_{OE^*}=h_{E^*}$, and Jensen's inequality for the moment differences, we obtain
\[\operatorname{Var}\bigl((h_E-h_{E^*})(W_0)\bigr)\lesssim\inf_{O^\top O=I_r}\E\norm{E(W_0)-OE^*(W_0)}^2=d^2(E,E^*).\]
Let $c>0$ be the constant in Assumption~\ref{ass:identification}. For $0\le\lambda\le1$, by Bernstein's inequality and a union bound at the $M$ centers, with probability at least $1-e^{-u}$, simultaneously at all centers, we have
\[
\begin{aligned}
-\frac{\lambda}{N}\sum_{i=1}^N(h_E-h_{E^*})(W_{0,i})
&\lesssim \sqrt{\frac{d^2(E,E^*)(1+\log M+u)}{N}}+\frac{1+\log M+u}{N}\\
&\le \frac{c}{4}d^2(E,E^*)+\frac{C(1+\log M+u)}{N}.
\end{aligned}
\]
For each $E$ and its center $F$, the pointwise bound gives $\|h_E-h_F\|_\infty\lesssim N^{-2}$. Also,
\[
\begin{aligned}
\bigl|d^2(E,E^*)-d^2(F,E^*)\bigr|
&\le\sup_{O^\top O=I_r}\E\bigl|\norm{E(W_0)-OE^*(W_0)}^2-\norm{F(W_0)-OE^*(W_0)}^2\bigr|\\
&\lesssim\|E-F\|_\infty .
\end{aligned}
\]
Absorbing the two extension errors into $C\frac{1+\log M+u}{N}$, evaluating at $\widehat E$, and integrating the tail, we obtain the following bound using $\E h_{E^*}(W_0)=0$ and the expected remainder bound.
\[
\begin{aligned}
\lambda\E\bigl(\mathcal P(\widehat E)-\widehat{\mathcal P}(\widehat E)\bigr)
&\le \frac{c}{4}\E d^2(\widehat E,E^*)+C\frac{1+\log M}{N}\\
&\le \frac14\E\bigl(\mathcal L_I(\widehat b,\widehat E)-\mathcal L_I(b^*,E^*)\bigr)
+\widetilde{\mathcal{O}} \left(\frac{N_I^{d_W}}{N}\right).
\end{aligned}
\]
Here the last step uses identification and projection at $\widehat E$.

\subsection{Proof of Theorem~\ref{thm:main-1}}
Substituting \eqref{eq:approx}, \eqref{eq:sample}, and \eqref{eq:whitening} into \eqref{eq:decomp}, we obtain
\[
\E\bigl(\mathcal L_I(\widehat b,\widehat E)-\mathcal L_I(b^*,E^*)\bigr)
\le \frac12\E\bigl(\mathcal L_I(\widehat b,\widehat E)-\mathcal L_I(b^*,E^*)\bigr)+\widetilde{\mathcal{O}} \left(N_I^{-\beta_I}+\frac{N_I^{d_W}}{N}\right).
\]
Absorbing the half term gives \eqref{eq:main}. Identification and projection give
\[
c \E d^2(\widehat E,E^*)\le\E\bigl(\mathcal L_I(b_{\widehat E}^*,\widehat E)-\mathcal L_I(b^*,E^*)\bigr)\le\E\bigl(\mathcal L_I(\widehat b,\widehat E)-\mathcal L_I(b^*,E^*)\bigr).
\]
For $N_I\asymp N^{\frac{1}{d_W+\beta_I}}$, we have $N_I^{-\beta_I}\asymp\frac{N_I^{d_W}}{N}\asymp N^{-\frac{\beta_I}{d_W+\beta_I}}$. Together with \eqref{eq:main}, this proves \eqref{eq:joint-rate}.

\section{Proofs for 
Section \ref{sec:theory-stage2}  and Section \ref{sec:stage2-sketch}
}\label{app:stage2-proofs}

\subsection{Proof of Lemma \ref{lem:II-decomp}}
The test draw $(W,Y,t,U)$ is independent of the training samples. By response sufficiency and the Gaussian score identity, we have
\[-\E\left[\frac{U}{\sigma_t} | t,Y_t,W,\mathbb D_1\right]=\frac{m_t\E[Y| t,Y_t,W]-Y_t}{\sigma_t^2}=s^*(t,Y_t,E^*(W)).\]
Jensen's inequality bounds the score second moment by $\frac{d_Y}{T-T_0}\int_{T_0}^T\sigma_t^{-2} dt<\infty$. The envelope for $\mathcal S$ gives the same integrability for $s$. Expanding the square and conditioning the mixed term on $t,Y_t,W,\mathbb D_1$, we obtain
\[
\begin{aligned}
\mathcal R_{II}(s,\widehat E)-\mathcal R_{II}(s^*,E^*)
&=\E\left[\norm{s(t,Y_t,\widehat E(W))-s^*(t,Y_t,E^*(W))}^2 | \mathbb D_1\right]\\
&=\frac{1}{T-T_0}\int_{T_0}^T\E\left[\norm{s(t,Y_t,\widehat E(W))-s^*(t,Y_t,E^*(W))}^2 | \mathbb D_1\right]dt.
\end{aligned}
\]
For $\widehat s$, condition on both training samples.

Inserting $\mathcal R_{II,\mathbb D_Y}$ and $\widehat{\mathcal R}_{II}$ at both score arguments, we obtain
\[
\begin{aligned}
\mathcal R_{II}(\widehat s,\widehat E)-\mathcal R_{II}(s,\widehat E)&=(\mathcal R_{II}-\mathcal R_{II,\mathbb D_Y})(\widehat s,\widehat E)-(\mathcal R_{II}-\mathcal R_{II,\mathbb D_Y})(s,\widehat E)\\
&~~+(\mathcal R_{II,\mathbb D_Y}-\widehat{\mathcal R}_{II})(\widehat s,\widehat E)-(\mathcal R_{II,\mathbb D_Y}-\widehat{\mathcal R}_{II})(s,\widehat E)\\
&~~+\widehat{\mathcal R}_{II}(\widehat s,\widehat E)-\widehat{\mathcal R}_{II}(s,\widehat E).
\end{aligned}
\]
The last line is nonpositive by empirical optimality. Adding $\mathcal R_{II}(s,\widehat E)-\mathcal R_{II}(s^*,E^*)$ gives \eqref{eq:II-decomp}. The common term $\frac{\|U\|_2^2}{\sigma_t^2}$ cancels in the perturbation contrast, leaving
\[
\begin{aligned}
(\mathcal R_{II,\mathbb D_Y}-\widehat{\mathcal R}_{II})(\widehat s,\widehat E)-(\mathcal R_{II,\mathbb D_Y}-\widehat{\mathcal R}_{II})(s,\widehat E)&=\frac1n\sum_i\E_{t,U}(G_{\widehat s,\widehat E}-G_{s,\widehat E})(t,U;W_i,Y_i)\\
&~~-\frac{1}{nm_2}\sum_{i,j}(G_{\widehat s,\widehat E}-G_{s,\widehat E})(t_{ij},U_{ij};W_i,Y_i).
\end{aligned}
\]
The expected contrast is bounded above by twice the left side of \eqref{eq:II-noise}.

\subsection{Proof of Lemma \ref{lem:II-stat}}
For sufficiently large $N_{II}$, $T_0<1<T$, $T-T_0\asymp\log N_{II}$, and $\sigma_t^2\asymp t\wedge1$. Splitting at $1$ bounds the time average of $\sigma_t^{-2}$ by $C\frac{\log(T_0^{-1})+T}{T-T_0}\lesssim1$. For the second moment of the perturbation contrast, the same split gives
\[\frac{1}{T-T_0}\int_{T_0}^T\frac{dt}{\sigma_t^4}\lesssim\frac{T_0^{-1}+T}{T-T_0}\lesssim1+\frac{1}{T_0\log N_{II}}.\]
On the clipped input box, let $(s_k)_{k=1}^{\mathcal N_\delta}$ be an internal uniform $\delta$-cover of $\mathcal S$. By Lemma~\ref{lem:NBound}, we have
\[\log\mathcal N_\delta\lesssim\mathcal S_s\mathcal D_s\log \left(\frac{\mathcal B_s\mathcal W_s\mathcal D_s}{\delta}\right)\lesssim N_{II}^{d_Y+r}\log^{13}N_{II}\left(\log^4N_{II}+\log\frac1\delta\right).\]
The state clipping extends the uniform bound from the box to all state inputs. Using internal centers retains the envelope for every $s_k$.
Conditional on $\mathbb D_1$, the labeled observations are independent. At $(w,y)$, write $Y_t=m_ty+\sigma_tU$ and let $\ell_s(w,y)=\E_{t,U}\norm{s(t,m_ty+\sigma_tU,\widehat E(w))+\frac{U}{\sigma_t}}^2$. Expanding the squares gives
\[
\ell_s(w,y)-\ell_v(w,y)=\E_{t,U}\Bigl\langle (s-v)(t,m_ty+\sigma_tU,\widehat E(w)),(s+v)(t,m_ty+\sigma_tU,\widehat E(w))+\frac{2U}{\sigma_t}\Bigr\rangle.
\]
By Cauchy--Schwarz and the score envelope, we obtain
\[
\begin{aligned}
|\ell_s(w,y)-\ell_v(w,y)|^2
&\lesssim \E_{t,U}\norm{(s-v)(t,Y_t,\widehat E(w))}^2 \E_{t,U}\frac{\log N_{II}+\|U\|_2^2}{\sigma_t^2}\\
&\lesssim\log N_{II} \E_{t,U}\norm{(s-v)(t,Y_t,\widehat E(w))}^2.
\end{aligned}
\]
The contrast has envelope $C\log N_{II}$ and conditional variance bounded by the expectation of the last line. For a cover pair $(s_k,s_l)$, by Bernstein's inequality and $ab\le \frac14 a^2+b^2$, with conditional probability at least $1-2e^{-u}$, we have
\[
\begin{aligned}
&(\mathcal R_{II}-\mathcal R_{II,\mathbb D_Y})(s_k,\widehat E)-(\mathcal R_{II}-\mathcal R_{II,\mathbb D_Y})(s_l,\widehat E)\\
&~~\le\sqrt{\frac{C\log N_{II} u}{n} \E \left[\norm{(s_k-s_l)(t,Y_t,\widehat E(W))}^2 | \mathbb D_1\right]}+\frac{C\log N_{II} u}{n}\\
&~~\le\frac14\E \left[\norm{(s_k-s_l)(t,Y_t,\widehat E(W))}^2 | \mathbb D_1\right]+\frac{C\log N_{II} u}{n}.
\end{aligned}
\]
Replace $u$ by $u+2\log\mathcal N_\delta$ and use the union bound. For $\|s-s_k\|_\infty,\|v-s_l\|_\infty\le\delta$, using the score envelope and the time average of $\sigma_t^{-1}$, we obtain $|\ell_s(w,y)-\ell_{s_k}(w,y)|\lesssim\delta\sqrt{\log N_{II}}$, with the same bound for $v$ and $s_l$. For the squared score difference, we have
\[\Big|\norm{(s-v)(t,Y_t,\widehat E(W))}^2-\norm{(s_k-s_l)(t,Y_t,\widehat E(W))}^2\Big|\lesssim\frac{\delta\sqrt{\log N_{II}}}{\sigma_t}.\]
Time averaging gives the same order for the squared score difference. Evaluate the uniform bound at $(\widehat s,s)$, holding both fitted arguments fixed in the test expectation. Integration of the tail gives
\[
\begin{aligned}
&\E\bigl[(\mathcal R_{II}-\mathcal R_{II,\mathbb D_Y})(\widehat s,\widehat E)-(\mathcal R_{II}-\mathcal R_{II,\mathbb D_Y})(s,\widehat E)\bigr]\\
&~~\le\frac14\E\norm{(\widehat s-s)(t,Y_t,\widehat E(W))}^2+\frac{C\log N_{II}(1+\log\mathcal N_\delta)}{n}+C\delta\sqrt{\log N_{II}}.
\end{aligned}
\]
Take $\delta=n^{-1}$ to obtain \eqref{eq:II-sample}.
Conditional on $\mathbb D_1,\mathbb D_Y$, the $nm_2$ perturbations are independent. The score envelope gives $|G_{s,\widehat E}(t,U;w,y)|\lesssim\frac{\log N_{II}+\sqrt{\log N_{II}}\|U\|_2}{\sigma_t^2}$ uniformly in $s,w,y$. Squaring and averaging over $t,U$ gives
\[\E_{t,U}\frac{(\log N_{II}+\sqrt{\log N_{II}}\|U\|_2)^2}{\sigma_t^4}\lesssim\log^2N_{II}\left(1+\frac{1}{T_0\log N_{II}}\right)\lesssim\frac{\log N_{II}}{T_0}.\]
For independent Rademacher signs $\varepsilon_{ij}$, symmetrization conditional on $\mathbb D_1,\mathbb D_Y$ uses one independent copy of each perturbation. Given both samples and the original perturbations, using $\cosh x\le e^{x^2/2}$ and the uniform score envelope, we obtain a common sub-Gaussian variance factor for all cover centers and both signs:
$$v_* = \frac{C}{(nm_2)^2}\sum_{i,j}\frac{(\log N_{II}+\sqrt{\log N_{II}}\|U_{ij}\|_2)^2}{\sigma_{t_{ij}}^4}.$$
Applying the sub-Gaussian case of Lemma~\ref{lem:maximal-inequality} conditionally with variance factor $v_*$ to the $2\mathcal N_\delta$ signed sums, and then Jensen's inequality, we obtain
\[
\begin{aligned}
&\E\max_k\left|\frac{1}{nm_2}\sum_{i,j}\left(\E_{t,U}G_{s_k,\widehat E}(t,U;W_i,Y_i)-G_{s_k,\widehat E}(t_{ij},U_{ij};W_i,Y_i)\right)\right|\\
&~~\le2\E\max_k\left|\frac{1}{nm_2}\sum_{i,j}\varepsilon_{ij}G_{s_k,\widehat E}(t_{ij},U_{ij};W_i,Y_i)\right|\\
&~~\lesssim\frac{\sqrt{\log(2\mathcal N_\delta)}}{nm_2}\left(\sum_{i,j}\E\frac{(\log N_{II}+\sqrt{\log N_{II}}\|U_{ij}\|_2)^2}{\sigma_{t_{ij}}^4}\right)^{\frac12}\\
&~~\lesssim\sqrt{\frac{\log N_{II}\log(2\mathcal N_\delta)}{nm_2T_0}}.
\end{aligned}
\]
For $\|s-s_k\|_\infty\le\delta$, we have
\[|G_{s,\widehat E}(t,U;w,y)-G_{s_k,\widehat E}(t,U;w,y)|\lesssim\frac{\delta(\sqrt{\log N_{II}}+\|U\|_2)}{\sigma_t}.\]
The two averages therefore incur an expected cover error at most $C\delta\sqrt{\log N_{II}}$. Taking $\delta=(nm_2)^{-1}$ gives \eqref{eq:II-noise}.

\subsection{Proof of Lemma \ref{lem:II-approx}}
For $z,z'\in[-K,K]^r$, using the density lower bound and bounded first derivatives with respect to $z$, we obtain
\[\KL\bigl(p_0(\cdot| z) \| p_0(\cdot| z')\bigr)\le\int_{[0,1]^{d_Y}}\frac{(p_0(y| z)-p_0(y| z'))^2}{p_0(y| z')} dy\lesssim\norm{z-z'}^2.\]
By the upper and lower density bounds, we have $p_0(y| z)\lesssim p_0(y| z')$ on the response support. Convolving with the common positive OU kernel, we obtain $p_t(y| z)\lesssim p_t(y| z')$, uniformly in $z,z'$, $y$, and $t>0$.

For the entropy calculation, use $\partial_t p_t=\nabla_y\cdot(yp_t+\nabla_y p_t)$. On the fixed interval $[T_0,T]$ for each $N_{II}$, the Gaussian mixture over the compact response support has Gaussian tails, scores of at most linear growth, and time derivatives bounded by a polynomial in $\|y\|_2$ times the density. Together with the two-sided density ratio this justifies differentiation and integration by parts. Using $\int\partial_t p_t(y| z) dy=0$, we obtain
\[
\begin{aligned}
\frac{d}{dt}\KL\bigl(p_t(\cdot| z) \| p_t(\cdot| z')\bigr)
&=\int\partial_t p_t(y| z)\log\frac{p_t(y| z)}{p_t(y| z')} dy\\
&~~-\int\frac{p_t(y| z)}{p_t(y| z')} \partial_t p_t(y| z') dy\\
&=-\int p_t(y| z)\left\langle y+s^*(t,y,z),s^*(t,y,z)-s^*(t,y,z')\right\rangle dy\\
&~~+\int p_t(y| z)\left\langle y+s^*(t,y,z'),s^*(t,y,z)-s^*(t,y,z')\right\rangle dy\\
&=-\int p_t(y| z)\norm{s^*(t,y,z)-s^*(t,y,z')}^2 dy.
\end{aligned}
\]
Integrating and applying data processing under the common OU kernel, we obtain
\[
\begin{aligned}
&\int_{T_0}^T\int p_t(y| z)\norm{s^*(t,y,z)-s^*(t,y,z')}^2 dy dt\\
&~~\le\KL\bigl(p_{T_0}(\cdot| z) \| p_{T_0}(\cdot| z')\bigr)\le\KL\bigl(p_0(\cdot| z) \| p_0(\cdot| z')\bigr)\lesssim\norm{z-z'}^2.
\end{aligned}
\]

Rescaling $[-K,K]^r$ to $[0,1]^r$ preserves all four regularity conditions in Assumption~\ref{ass:II-response}, with fixed changes to the constants. Apply \cite[Lemma 4.2]{chen2026} at smoothness $\beta_{II}$ and time $\frac t2$. Its transition multipliers $e^{-2u}$ and $1-e^{-4u}$ at $u=\frac t2$ equal $m_t$ and $\sigma_t^2$. The time interval maps to $\frac{T_0}{2}=N_{II}^{-\frac{2\beta_{II}}{\beta_{II}\wedge1}}$ and $\frac{T}{2}=\beta_{II}\log N_{II}-\frac{T_0}{2}$.
The affine changes of time and $z$ preserve the network orders and output envelope. For the resulting comparison $s_0$, uniformly in $t,z$, we have
\[\int p_t(y| z)\norm{s_0(t,y,z)-s^*(t,y,z)}^2 dy\lesssim\frac{N_{II}^{-2\beta_{II}}\log N_{II}}{\sigma_t^2}.\]
State clipping preserves this bound on the state box and the output envelope everywhere. To bound the contribution outside the box after clipping, take the forward law with $Y\sim p_0(\cdot| z)$ and independent $U$ for each $z\in[-K,K]^r$, including values outside the support of $\mathcal L(E^*(W))$. By the Gaussian score identity and conditional Jensen's inequality, for the clipped $s_0$, we obtain
\[
\begin{aligned}
&\int_{\|y\|_\infty>C\sqrt{\log N_{II}}}p_t(y| z)\norm{s_0(t,y,z)-s^*(t,y,z)}^2 dy\\
&~~\lesssim\frac{1}{\sigma_t^2}\E \left[(\log N_{II}+\|U\|_2^2)\mathbf 1_{\{\|Y_t\|_\infty>C\sqrt{\log N_{II}}\}} | t,z\right].
\end{aligned}
\]
Here $\|Y_t\|_\infty\le1+\|U\|_\infty$. The Gaussian union bound with sufficiently large $C$ makes the event probability $\mathcal O(N_{II}^{-4\beta_{II}-2})$. By Cauchy--Schwarz and the finite fourth moment of $U$, the last expectation is $\mathcal O((\log N_{II})N_{II}^{-2\beta_{II}-1})$. The full uniform approximation bound therefore holds for the clipped $s_0$.

By the measurable maximum theorem, choose a $\mathbb D_1$-measurable minimizer $O$ of the alignment objective, which is continuous on the compact orthogonal group. Nonexpansiveness of clipping gives
\[
\E \left[\norm{\clip(O^\top\widehat E(W),-K,K)-E^*(W)}^2 | \mathbb D_1\right]\le \E \left[\norm{\widehat E(W)-OE^*(W)}^2 | \mathbb D_1\right]=d^2(\widehat E,E^*).
\]
Using the allowed alignment and clipping of $z$, we obtain $s(t,y,z)=s_0(t,y,\clip(O^\top z,-K,K))\in\mathcal S$. At a test $W$, take $z=E^*(W)$ and $z'=\clip(O^\top\widehat E(W),-K,K)$. Conditional on $\mathbb D_1,W$, the law of $Y_t$ is $p_t(\cdot| z)$, and we have
\[
\begin{aligned}
\int p_t(y| z)\norm{s_0(t,y,z')-s^*(t,y,z)}^2 dy&\le 2\int p_t(y| z)\norm{s_0(t,y,z')-s^*(t,y,z')}^2 dy\\
&~~+2\int p_t(y| z)\norm{s^*(t,y,z')-s^*(t,y,z)}^2 dy.
\end{aligned}
\]
Applying the density ratio and network bound to the first term, the entropy calculation to the time integral of the second, and then averaging and using the alignment bound, we obtain
\[
\begin{aligned}
\E\int_{T_0}^T\norm{s(t,Y_t,\widehat E(W))-s^*(t,Y_t,E^*(W))}^2 dt&\lesssim N_{II}^{-2\beta_{II}}\log N_{II}\int_{T_0}^T\frac{dt}{\sigma_t^2}+\E d^2(\widehat E,E^*)\\
&~~\lesssim N_{II}^{-2\beta_{II}}\log^2 N_{II}+\E d^2(\widehat E,E^*).
\end{aligned}
\]

\subsection{Proof of Lemma~\ref{thm:II-main}}
Take $s$ from Lemma~\ref{lem:II-approx}. By \eqref{eq:II-decomp}, \eqref{eq:II-sample}, and \eqref{eq:II-noise}, we obtain
\[
\begin{aligned}
\E\bigl(\mathcal R_{II}(\widehat s,\widehat E)-\mathcal R_{II}(s^*,E^*)\bigr)&\le\E\bigl(\mathcal R_{II}(s,\widehat E)-\mathcal R_{II}(s^*,E^*)\bigr)+\frac14\E\norm{(\widehat s-s)(t,Y_t,\widehat E(W))}^2\\
&~~+\widetilde{\mathcal{O}}\left(\frac{N_{II}^{d_Y+r}}{n}+\sqrt{\frac{N_{II}^{d_Y+r}}{nm_2T_0}}\right).
\end{aligned}
\]
Splitting the squared norm at $s^*(t,Y_t,E^*(W))$ and using the risk identity in Lemma~\ref{lem:II-decomp} gives
\[
\frac14\E\norm{(\widehat s-s)(t,Y_t,\widehat E(W))}^2
\le\frac12\E\bigl(\mathcal R_{II}(\widehat s,\widehat E)-\mathcal R_{II}(s^*,E^*)\bigr)+\frac12\E\bigl(\mathcal R_{II}(s,\widehat E)-\mathcal R_{II}(s^*,E^*)\bigr).
\]
Absorbing the fitted excess and multiplying by $T-T_0\asymp\log N_{II}$ gives
\[
\begin{aligned}
\E\int_{T_0}^T\norm{\widehat s(t,Y_t,\widehat E(W))-s^*(t,Y_t,E^*(W))}^2 dt&\le3\E\int_{T_0}^T\norm{s(t,Y_t,\widehat E(W))-s^*(t,Y_t,E^*(W))}^2 dt\\
&~~+\widetilde{\mathcal{O}}\left(\frac{N_{II}^{d_Y+r}}{n}+\sqrt{\frac{N_{II}^{d_Y+r}}{nm_2T_0}}\right).
\end{aligned}
\]
With the prescribed choices, we have $\frac{N_{II}^{d_Y+r}}{n}\asymp N_{II}^{-2\beta_{II}}$ and $m_2T_0\asymp N_{II}^{2\beta_{II}}$. Thus, both sampling terms have order $N_{II}^{-2\beta_{II}}$ up to logarithmic factors.
For the stated choices, $\log n$, $\log(nm_2)$, and $\log N_{II}$ have the same order. The cover bound contributes at most $\log^{17}N_{II}$ beyond $N_{II}^{d_Y+r}$. Including the time interval length gives logarithmic factors $\log^{19}n$ for the labeled term and $\log^{10}n$ for the perturbation term. Substitution of \eqref{eq:II-approx-rate} gives \eqref{eq:II-main}.

\subsection{Proof of Lemma \ref{lem:II-tv}}

Condition on $\mathbb D_1,\mathbb D_2,W=w$. Write $z_*=E^*(w)$, $\widehat z=\widehat E(w)$, and, by sufficiency, $P(\cdot| w)=p_0(\cdot| z_*)$. Using the triangle inequality and $(a+b+c)^2\le3(a^2+b^2+c^2)$, we obtain \eqref{eq:II-tv-decomp}.
For $t=T-u$, the reversed forward process $Z$ has transition kernel
\[\mathbb P(Z_{u+\delta}\in dv| Z_u=x)=\frac{p_{t-\delta}(v| z_*) \varphi_{\sigma_\delta}(x-m_\delta v)}{p_t(x| z_*)} dv,\]
Here $\varphi_{\sigma_\delta}$ is the density of $\mathcal N(0,\sigma_\delta^2I_{d_Y})$. Differentiating the numerator of the conditional expectation of a smooth compactly supported $f$ at $\delta=0$, with $p_t=p_t(\cdot| z_*)$, we obtain
\[
\begin{aligned}
\lim_{\delta\downarrow0}\frac{\E[f(Z_{u+\delta})| Z_u=x]-f(x)}{\delta}
&=\frac{\nabla\cdot(xfp_t)+\Delta(fp_t)-f\partial_t p_t}{p_t}(x)\\
&=\bigl(x+2s^*(t,x,z_*)\bigr)\cdot\nabla f(x)+\Delta f(x),
\end{aligned}
\]
using $\partial_t p_t=\nabla\cdot(xp_t)+\Delta p_t$. Differentiating the Gaussian mixture gives
\[s^*(t,x,z_*)=-\frac{x-m_t\E[Y| Y_t=x,E^*(W)=z_*]}{\sigma_t^2}.\]
Differentiating the posterior mean gives
\[\nabla_xs^*(t,x,z_*)=-\frac{I_{d_Y}}{\sigma_t^2}+\frac{m_t^2}{\sigma_t^4}\operatorname{Cov}(Y| Y_t=x,E^*(W)=z_*).\]
Since $Y$ is bounded and $t\ge T_0>0$, the score is globally Lipschitz and has linear growth in $x$. Starting at $Z_0\sim p_T(\cdot| z_*)$, we have the reverse SDE
\[dZ_u=\bigl(Z_u+2s^*(T-u,Z_u,z_*)\bigr) du+\sqrt{2} dB_u.\]
Let $\mathsf P$ be the law of $Z$ and $\mathsf Q$ that of the continuous EM interpolation $X$ starting from the same law. The reverse drift is
\[F_u(\omega)=\omega_u+2s^*(T-u,\omega_u,z_*).\]
On $u_k\le u<u_{k+1}$, the EM drift is evaluated at the left endpoint,
\[G_u(\omega)=\omega_{u_k}+2\widehat s(T-u_k,\omega_{u_k},\widehat z).\]
For $\rho_R=\inf\{u:\|\omega_u\|_2\ge R\}$, let $\mathsf Q_R$ use $G_u$ up to $\rho_R$ and $F_u$ afterward. The stopped drift difference is bounded. Girsanov's formula gives
\[
\begin{aligned}
\log\frac{d\mathsf Q_R}{d\mathsf P}(Z)
&=\frac{1}{\sqrt{2}}\int_0^{(T-T_0)\wedge\rho_R}(G_u-F_u)(Z)\cdot dB_u\\
&~~-\frac14\int_0^{(T-T_0)\wedge\rho_R}\|(G_u-F_u)(Z)\|_2^2 du.
\end{aligned}
\]
Since the stochastic integral has mean zero under $\mathsf P$, we obtain
\[\KL(\mathsf P \| \mathsf Q_R)=\frac14\E_{\mathsf P}\int_0^{(T-T_0)\wedge\rho_R}\|(F_u-G_u)(Z)\|_2^2 du.\]
The EM interpolation and the stopped comparison driven by the same Brownian motion agree up to exit. We therefore have
\[\TV(\mathsf Q_R,\mathsf Q)\le\mathsf Q \left(\sup_{0\le u\le T-T_0}\|X_u\|_2\ge R\right)\longrightarrow0.\]
Lower semicontinuity of relative entropy gives
\[\KL(\mathsf P \| \mathsf Q)\le\liminf_{R\to\infty}\KL(\mathsf P \| \mathsf Q_R)\le\frac14\int_0^{T-T_0}\E_{\mathsf P}\|(F_u-G_u)(Z)\|_2^2 du.\]
Each affine layer of $\widehat s$ has operator norm at most $(\mathcal W_s\vee(d_Y+r+1))\mathcal B_s$. ReLU and clipping are $1$-Lipschitz, so the logarithm of the squared Lipschitz bound is at most
\[2(\mathcal D_s+1)\log\bigl((\mathcal W_s\vee(d_Y+r+1))\mathcal B_s\bigr)\le C\log^8 N_{II}.\]
For $t=T-u$ and $\delta=u-u_k$, we have
\[
\begin{aligned}
(F_u-G_u)(Z)
&=Z_u-Z_{u_k}+2\bigl(s^*(t,Z_u,z_*)-\widehat s(t,Z_u,\widehat z)\bigr)\\
&~~+2\bigl(\widehat s(t,Z_u,\widehat z)-\widehat s(t+\delta,Z_{u_k},\widehat z)\bigr).
\end{aligned}
\]
Using the time and state Lipschitz bound, we control the last term by
\[
\begin{aligned}
\|(F_u-G_u)(Z)\|_2^2
&\lesssim\|\widehat s(t,Z_u,\widehat z)-s^*(t,Z_u,z_*)\|_2^2\\
&~~+\exp(C\log^8N_{II})\bigl(\|Z_u-Z_{u_k}\|_2^2+\delta^2\bigr).
\end{aligned}
\]
The pair $(Z_u,Z_{u_k})$ has the conditional law of $(Y_t,Y_{t+\delta})$, with $Y_{t+\delta}=m_\delta Y_t+\sigma_\delta U'$ and $U'\sim\mathcal N(0,I_{d_Y})$ independent of $Y_t$. Since $Y$ is bounded and $m_t^2+\sigma_t^2=1$, we have $\E[\|Y_t\|_2^2| W=w]\le d_Y$. Hence, we obtain
\[\E_{\mathsf P}\|Z_u-Z_{u_k}\|_2^2=(1-m_\delta)^2\E[\|Y_t\|_2^2| W=w]+d_Y\sigma_\delta^2\lesssim\delta.\]
For $h_k\le h\le1$, integration over the grid gives
\[\sum_k\int_{u_k}^{u_{k+1}}(\delta+\delta^2) du=\sum_k\left(\frac{h_k^2}{2}+\frac{h_k^3}{3}\right)\le h(T-T_0).\]
Substituting these bounds and $Z_u\sim p_{T-u}(\cdot| z_*)$ into the path entropy bound, we obtain
\[
\begin{aligned}
\KL(\mathsf P \| \mathsf Q)
&\lesssim \int_{T_0}^{T}\E \left[\norm{\widehat s(t,Y_t,\widehat z)-s^*(t,Y_t,z_*)}^2| W=w,\mathbb D_1,\mathbb D_2\right]dt\\
&~~+h(T-T_0)\exp(C\log^8N_{II}).
\end{aligned}
\]
By endpoint projection and Pinsker's inequality, we obtain
\[\TV^2\bigl(\widetilde P(\cdot| w),p_{T_0}(\cdot| z_*)\bigr)\le\frac12\KL\bigl(p_{T_0}(\cdot| z_*) \| \widetilde P(\cdot| w)\bigr)\le\frac12\KL(\mathsf P \| \mathsf Q).\]
For $\gamma=\mathcal N(0,I_{d_Y})$, by convexity of relative entropy and the Gaussian formula, we obtain
\[
\begin{aligned}
\KL\bigl(p_T(\cdot| z_*) \| \gamma\bigr)
&\le\E \left[\KL\bigl(\mathcal N(m_TY,\sigma_T^2I_{d_Y}) \| \gamma\bigr)| W=w\right]\\
&\le\frac{d_Y}{2}\bigl(m_T^2+\sigma_T^2-1-\log\sigma_T^2\bigr)\\
&=-\frac{d_Y}{2}\log(1-e^{-2T})\lesssim e^{-2T}.
\end{aligned}
\]
Since the two EM laws use the same transition kernels, we have
\[\TV^2\bigl(\widehat P(\cdot| w),\widetilde P(\cdot| w)\bigr)\le\TV^2\bigl(\gamma,p_T(\cdot| z_*)\bigr)\le\frac12\KL\bigl(p_T(\cdot| z_*) \| \gamma\bigr).\]
Let $\mathsf Q_\gamma$ be the EM path law with Gaussian initialization. By the chain rule at the initial state and endpoint projection, we obtain
\[
\begin{aligned}
\KL\bigl(p_{T_0}(\cdot| z_*) \| \widehat P(\cdot| w)\bigr)
&\le\KL(\mathsf P \| \mathsf Q_\gamma)\\
&=\KL(\mathsf P \| \mathsf Q)+\KL\bigl(p_T(\cdot| z_*) \| \gamma\bigr).
\end{aligned}
\]
Use the zero extension of $p_0(\cdot| z_*)$. On the overlap with the translated cube, the density difference is bounded by $C\|v\|_2^{\beta_{II}\wedge1}$. The complement within the two cubes has volume at most $2\sum_{j=1}^{d_Y}|v_j|$. For $\|v\|_2\le1$, we have
\[\|p_0(\cdot-v| z_*)-p_0(\cdot| z_*)\|_1\lesssim\|v\|_2^{\beta_{II}\wedge1}+\sum_{j=1}^{d_Y}|v_j|\lesssim\|v\|_2^{\beta_{II}\wedge1}.\]
For larger shifts, the left side is at most $2$. On $[0,m_{T_0}]^{d_Y}$, the shift from $y$ to $\frac{y}{m_{T_0}}$ is bounded by $\sqrt{d_Y}(1-m_{T_0})$. The Jacobian change and the volume of the remaining strip are $\mathcal O(1-m_{T_0})$. Hence, we obtain
\[\left\|m_{T_0}^{-d_Y}p_0\left(\frac{\cdot}{m_{T_0}}| z_*\right)-p_0(\cdot| z_*)\right\|_1\lesssim(1-m_{T_0})^{\beta_{II}\wedge1}.\]
Averaging translations by $\sigma_{T_0}U$ and using translation invariance of the $L^1$ norm gives
\[
\begin{aligned}
2\TV\bigl(p_{T_0}(\cdot| z_*),p_0(\cdot| z_*)\bigr)
&\le\left\|m_{T_0}^{-d_Y}p_0\left(\frac{\cdot}{m_{T_0}}| z_*\right)-p_0(\cdot| z_*)\right\|_1\\
&~~+\E\|p_0(\cdot-\sigma_{T_0}U| z_*)-p_0(\cdot| z_*)\|_1\\
&\lesssim (1-m_{T_0})^{\beta_{II}\wedge1}+\sigma_{T_0}^{\beta_{II}\wedge1}\E\|U\|_2^{\beta_{II}\wedge1}\\
&\lesssim T_0^{\frac{\beta_{II}\wedge1}{2}}.
\end{aligned}
\]
Squaring the last bound, substituting the three endpoint bounds into \eqref{eq:II-tv-decomp}, and taking expectations, we obtain the result.

\subsection{Proof of Lemma~\ref{thm:II-distribution}}

The chosen times give $T_0^{\beta_{II}\wedge1}=2^{\beta_{II}\wedge1}N_{II}^{-2\beta_{II}}$ and $e^{-2T}=e^{2T_0}N_{II}^{-4\beta_{II}}$. Since $T-T_0\asymp\log N_{II}$, the step-size condition gives
\[h(T-T_0)\exp(C\log^8N_{II})\lesssim N_{II}^{-2\beta_{II}}.\]
Combining Lemma~\ref{lem:II-tv}, \eqref{eq:II-main}, and \eqref{eq:joint-rate}, we obtain
\[
\begin{aligned}
\E \TV^2\bigl(\widehat P(\cdot| W),P(\cdot| W)\bigr)
&\lesssim \E d^2(\widehat E,E^*)+\widetilde{\mathcal{O}}(N_{II}^{-2\beta_{II}})\\
&=\widetilde{\mathcal{O}} \left(N^{-\frac{\beta_I}{d_W+\beta_I}}+n^{-\frac{2\beta_{II}}{2\beta_{II}+d_Y+r}}\right).
\end{aligned}
\]
The proof of Lemma~\ref{lem:II-tv} yields the same bound for $\E\KL(p_{T_0}(\cdot| E^*(W)) \| \widehat P(\cdot| W))$. Using eventual monotonicity of $N^{-\frac{\beta_I}{d_W+\beta_I}}(\log N)^C$ and the stated lower bound on $N$, we have
\[N^{-\frac{\beta_I}{d_W+\beta_I}}(\log N)^C\lesssim n^{-\frac{2\beta_{II}}{2\beta_{II}+d_Y+r}}(\log n)^C.\]

\subsection{Proof of Theorem~\ref{cor:est}}
Given the training data and $W=w$, write $\E_*$ for expectation over independent draws from $\widehat P(\cdot| w)$. With the prescribed $m$, we absorb the Monte Carlo term in parts (1)--(4), since
\[\frac{1}{m}\lesssim n^{-\frac{2\beta_{II}}{2\beta_{II}+1+r}}\le n^{-\frac{2\beta_{II}}{2\beta_{II}+d_Y+r}}.\]

\begin{enumerate}
\item Let $p,q$ be the densities of $p_{T_0}(\cdot| E^*(w))$ and $\widehat P(\cdot| w)$. Factoring $p-q=(\sqrt p-\sqrt q)(\sqrt p+\sqrt q)$ and applying Cauchy--Schwarz, we obtain
\[\norm{\int y(p-q) dy}^2\le 2\int\norm{y}^2(p+q) dy\int(\sqrt p-\sqrt q)^2 dy.\]
For the second factor, Jensen's inequality under $p$ gives
\[\int(\sqrt p-\sqrt q)^2 dy=2\left(1-\int\sqrt{pq} dy\right)\le-2\log\int\sqrt{pq} dy\le\KL(p \| q).\]
The first factor is bounded under the moment condition, since $\E[\|Y_{T_0}\|_2^2| W=w]\le d_Y$. The conditional mean at $T_0$ is $m_{T_0}\mu(w)$. We therefore have
\[
\begin{aligned}
\norm{\widehat\mu(w)-\mu(w)}^2
&\le 2\norm{\widehat\mu(w)-m_{T_0}\mu(w)}^2+2(1-m_{T_0})^2\norm{\mu(w)}^2\\
&\lesssim\KL(p \| q)+T_0^2.
\end{aligned}
\]
For the Monte Carlo mean, we add the variance of an average of $m$ independent draws to obtain
\[
\begin{aligned}
\E_*\norm{\widehat\mu_m(w)-\mu(w)}^2
&=\norm{\widehat\mu(w)-\mu(w)}^2+\frac1m\E_*\norm{Y^{(1)}-\widehat\mu(w)}^2\\
&\le\norm{\widehat\mu(w)-\mu(w)}^2+\frac{C}{m}.
\end{aligned}
\]
Averaging and using the endpoint entropy bound and $T_0^2\lesssim N_{II}^{-2\beta_{II}}$, we obtain the mean squared error bounds.

\item For scalar $Y$, suppress $w$ in the CDFs. Total variation bounds $\|\widehat F-F\|_\infty$. Symmetrization with an independent copy of the draws, followed by ordering the draws, gives
\[
\begin{aligned}
\E_*\|\widehat F_m-\widehat F\|_\infty^2
&\le\frac{4}{m^2}\E_*\E_{\varepsilon}\sup_y\left|\sum_{b=1}^m\varepsilon_b\mathbf 1_{\{Y^{(b)}\le y\}}\right|^2\\
&\le\frac{4}{m^2}\E_\varepsilon\max_{0\le k\le m}\left|\sum_{b=1}^k\varepsilon_b\right|^2\le\frac{16}{m},
\end{aligned}
\]
where we use independent Rademacher signs $\varepsilon_b$ and Doob's $L^2$ inequality for their partial sums. Thus, we have
\[\E_*\|\widehat F_m-F\|_\infty^2\le2\|\widehat F-F\|_\infty^2+\frac{32}{m}.\]
Averaging and applying \eqref{eq:law-rate}, we obtain the result.

\item For $x=H^{-1}(p)$, $H(x-)\le p\le H(x)$ and continuity of $F$ give $|F(x)-p|\le\|H-F\|_\infty$. On $[0,1]$, the density lower bound gives $|x-q_p(w)|\lesssim|F(x)-p|$. If $x<0$, then $H(x)\ge p$. If $x>1$, then $1-H(x-)\ge1-p$. Outside $[0,1]$, these tail probabilities give $x^2\min(p,1-p)\le\int y^2 dH(y)$ and $\|H-F\|_\infty\ge\min(p,1-p)$. Using $|x-q_p(w)|^2\le2x^2+2$ there gives the bound for all $x$,
\[\bigl|H^{-1}(p)-q_p(w)\bigr|^2\lesssim\left(1+\int y^2 dH(y)\right)\|H-F\|_\infty^2.\]
For $H=\widehat F$, the multiplier is bounded by the moment condition.
For $m\ge2$, let $\widehat F_{m,-1}$ be the empirical CDF omitting $Y^{(1)}$. We then have
\[\widehat F_m(y)-\widehat F(y)=\frac{m-1}{m}\bigl(\widehat F_{m,-1}(y)-\widehat F(y)\bigr)+\frac{\mathbf 1_{\{Y^{(1)}\le y\}}-\widehat F(y)}{m}.\]
The first term is independent of $Y^{(1)}$ conditionally on the training data and $W=w$. The empirical CDF bound gives
\[
\begin{aligned}
\E_*\bigl[\|\widehat F_m-F\|_\infty^2| Y^{(1)}\bigr]
&\lesssim\|\widehat F-F\|_\infty^2+\left(\frac{m-1}{m}\right)^2\frac{16}{m-1}+\frac{1}{m^2}\\
&\lesssim\|\widehat F-F\|_\infty^2+\frac1m.
\end{aligned}
\]
Using exchangeability in the empirical second moment, we obtain
\[
\begin{aligned}
\E_*|\widehat q_{p,m}(w)-q_p(w)|^2
&\lesssim\E_*\left[\left(1+\frac1m\sum_{b=1}^m|Y^{(b)}|^2\right)\|\widehat F_m-F\|_\infty^2\right]\\
&=\E_*\left[(1+|Y^{(1)}|^2)\|\widehat F_m-F\|_\infty^2\right]\\
&\lesssim\|\widehat F-F\|_\infty^2+\frac1m.
\end{aligned}
\]
For $m=1$, $\widehat q_{p,1}(w)=Y^{(1)}$ and $\E_*|Y^{(1)}-q_p(w)|^2\le2\E_*|Y^{(1)}|^2+2$. Averaging and using part (2) gives the quantile bounds.

\item For $H=\widehat F$ or $\widehat F_m$, by continuity of $F$ and the quantile probability bound, we obtain
\[
\begin{aligned}
&\left|P \left(\left[H^{-1} \left(\frac{\alpha}{2}\right),H^{-1} \left(1-\frac{\alpha}{2}\right)\right]\Bigm|w\right)-(1-\alpha)\right|\\
&\quad=\left|F \left(H^{-1} \left(1-\frac{\alpha}{2}\right)\right)-F \left(H^{-1} \left(\frac{\alpha}{2}\right)\right)-(1-\alpha)\right|\le2\|H-F\|_\infty .
\end{aligned}
\]
Part (2) gives the squared mass error after averaging. The maximum squared endpoint error is at most the sum of the two squared quantile errors from part (3).

\item Let $I(w)$ be the conformal prediction interval from either method. Write $k=\lceil(n'+1)(1-\alpha)\rceil\le n'$. The threshold $c$ is the $k$-th smallest calibration score. The event $Y\in I(W)$ occurs exactly when the test score is at most $c$.
Conditional on the training data, the calibration and test scores are exchangeable. This also holds for the Monte Carlo version with independent draws for each unit. With independent random tie breaking, the test rank is uniform on $1,\ldots,n'+1$ \cite{romano2019conformalized}. When the test rank is at most $k$, we have $Y\in I(W)$. Hence, we obtain
\[
\mathbb P\bigl(Y\in I(W)\bigr)\ge\frac{k}{n'+1}\ge 1-\alpha.
\]
If the calibration and test scores are almost surely distinct, the coverage event is equivalent to the test rank being at most $k$. Hence, we have
\[
\mathbb P\bigl(Y\in I(W)\bigr)=\frac{k}{n'+1}<1-\alpha+\frac{1}{n'+1},
\]
where the strict inequality follows from $k=\lceil(n'+1)(1-\alpha)\rceil<(n'+1)(1-\alpha)+1$. This proves both bounds for each method and its Monte Carlo version under the stated distinctness condition.
\end{enumerate}

\section{Auxiliary Results}\label{sec:auxiliary-results}
We collect the ReLU approximation, covering number, and maximal inequalities used in the preceding proofs.

\begin{lemma}[\citealt{jiao2025deep}, Supplementary Lemma~6.1]\label{lem:approximation-stage-1Error}
Assume that $f:[0,1]^d\to\mathbb R$ has H\"older norm at most a fixed $L>0$, with $\varsigma=k+\eta$, $k\in\mathbb N_0$, and $\eta\in(0,1]$. For every $\varepsilon\in(0,1)$, there exists a ReLU network $\psi$ with depth $\mathcal D=\mathcal{O}(1+\log(1/\varepsilon))$, sparsity $\mathcal S=\mathcal{O}(\varepsilon^{-d/\varsigma}(1+\log(1/\varepsilon)))$, and parameter bound $\mathcal B=\mathcal{O}(\varepsilon^{-d/\varsigma})$ such that
$$\|f-\psi\|_\infty\le\varepsilon.$$
The constants depend only on $d,\varsigma,L$.
\end{lemma}
\begin{lemma}[Lemma 20 of \cite{feng2024deep}]\label{lem:NBound}
Let $\mathcal{F}$ be the ReLU DNNs with width $\mathcal{W}$, depth $\mathcal{D}$, and size $\mathcal{S}$. Assume that the parameters of $\mathcal{F}$ are bounded by a constant $\mathcal{B}>0$. Then, for each $\delta > 0$, we have
	$$
	\log\mathcal{N}(\mathcal{F},~\delta,~\|\cdot\|_{\infty})\leq\mathcal{O}(\mathcal{S}\mathcal{D}\log(\mathcal{B}\mathcal{W}\mathcal{D}/\delta)).
	$$
\end{lemma}

\begin{lemma}[Theorem 2.5 of \cite{boucheron2013concentration}]
\label{lem:maximal-inequality}
Let $Z_1,\ldots,Z_N$ be real-valued random variables such that, for every $\lambda\in(0,b)$ and $i=1,\ldots,N$, the logarithm of the moment generating function of $Z_i$ satisfies $\psi_{Z_i}(\lambda)\leq\psi(\lambda)$, where $\psi$ is convex and continuously differentiable on $[0,b)$, with $0<b\leq\infty$ and $\psi(0)=\psi^\prime(0)=0$. Then, we have
\[
\mathbb{E}\max_{i=1,\ldots,N}Z_i\leq\psi^{*-1}(\log N).
\]
In particular, if the $Z_i$ are sub-Gaussian with variance factor $v$, that is, $\psi(\lambda)=\lambda^2v/2$ for every $\lambda\in(0,\infty)$, we have
\[
\mathbb{E}\max_{i=1,\ldots,N}Z_i\leq\sqrt{2v\log N}.
\]
\end{lemma}

\bibliographystyle{spbasic}
\bibliography{ref}
 
\end{document}